\documentclass[letterpaper]{article} 
\usepackage{aaai2027}  
\usepackage[hyphens]{url}  
\usepackage{graphicx} 
\usepackage{natbib}  
\usepackage{caption} 
\usepackage{amsmath,amssymb}
\usepackage{booktabs}
\usepackage{array}
\usepackage{multirow}

\usepackage[percent]{overpic}

\newcommand{\best}[1]{\textbf{#1}}
\newcommand{\second}[1]{\underline{#1}}

\title{Bridging Generation and Ranking in Graph-Edit Retrosynthesis}
\author{
    Shuyang Jiao\textsuperscript{\rm 1,2},
    Xiaoyu Xing\textsuperscript{\rm 1,2},
    Chengcheng Xu\textsuperscript{\rm 1,2},
    Wenzhuo Song\textsuperscript{\rm 3},
    Xueyan Liu\textsuperscript{\rm 1,2}\corresponding
}

\affiliations{
    \textsuperscript{\rm 1}College of Computer Science and Technology, Jilin University, Changchun, China\\
    \textsuperscript{\rm 2}Key Laboratory of Symbolic Computation and Knowledge Engineering of Ministry of Education, Jilin University, Changchun, China\\
    \textsuperscript{\rm 3}Northeast Normal University, Changchun, China\\
    xueyanliu@jlu.edu.cn
}

\begin{document}

\maketitle
\begin{abstract}
Single-step retrosynthesis predicts the reactants of a target product, and these predictions guide the expansion of candidate routes in computer-aided synthesis planning. Under limited search budgets, higher-ranked predictions are typically explored earlier, making top-1 accuracy particularly relevant. 
Graph-edit models, an important class of retrosynthesis methods, may generate the ground-truth reactants within the beam without ranking them first, revealing a \emph{generation--ranking gap}.
On USPTO-50K, a reproduced Graph2Edits baseline places the ground-truth reactants within its top-10 candidates for $90.4\%$ of reactions, but ranks them first for only $55.1\%$. To investigate this gap, we examine three aspects of candidate ranking: trajectory scoring, prediction stability, and the mismatch between stepwise training and beam-level decoding.
Based on these analyses, we propose \emph{FoRD}, a ranking-aware training-and-decoding framework for graph-edit retrosynthesis.
FoRD combines length-normalized decoding with a two-view training objective built on label-smoothed supervision and Focused R-Drop. Length normalization mitigates trajectory-length bias, while label smoothing regularizes per-step action prediction. Focused R-Drop focuses cross-view consistency on high-probability actions and the ground-truth edit, reinforces the ground-truth action, applies a local margin against its strongest alternative, and aligns gold-path scores across stochastic views. 
Experiments on USPTO-50K demonstrate top-1 improvements across multiple retrosynthesis backbones and competitive performance in both reaction-class-unknown and reaction-class-known settings, without relying on external chemical knowledge.
\end{abstract}

\section{Introduction}
Retrosynthesis prediction---inferring a set of plausible reactants for a given target product---is a foundational step in computer-aided synthesis planning, in which a target molecule is recursively decomposed into purchasable precursors~\citep{corey1991logic,segler2018planning}. Under a finite search budget, the ordering of single-step predictions influences which disconnections are explored first and can affect the efficiency and outcome of synthesis planning.

\begin{figure}[t]
\centering
\includegraphics[width=\columnwidth]{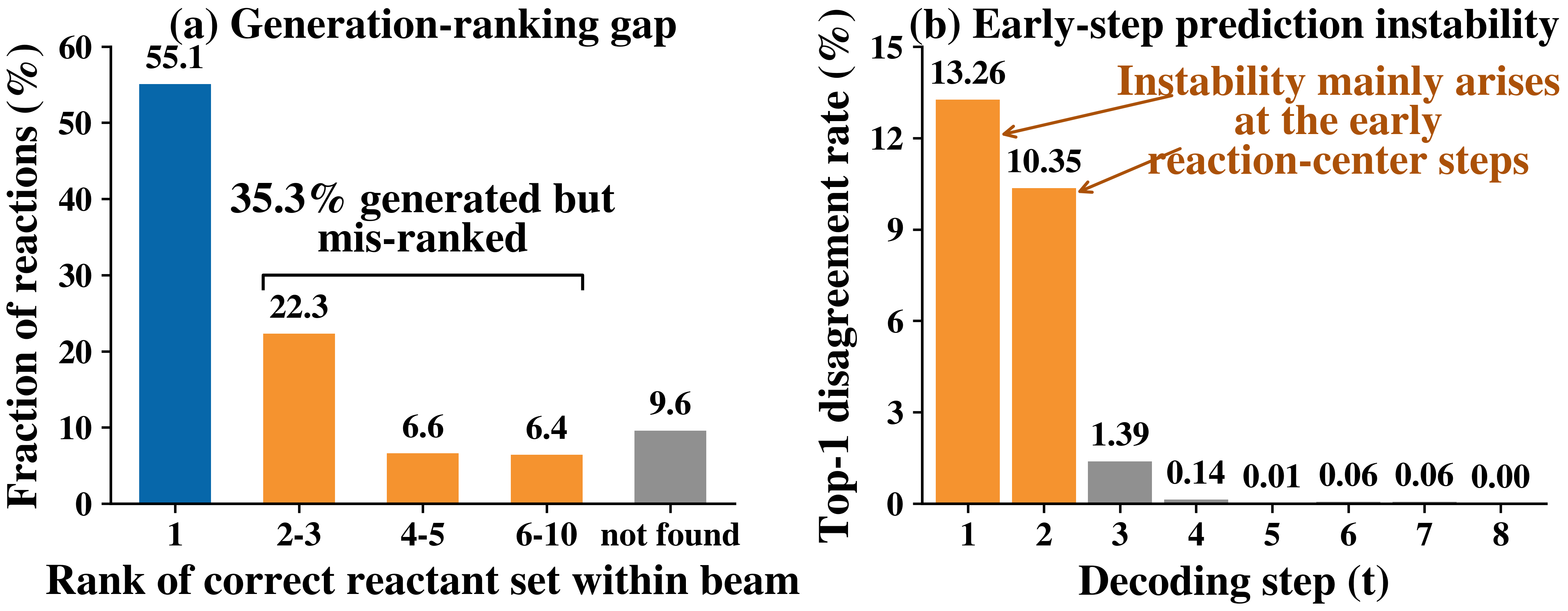}
\caption{Generation--ranking gap and early-step prediction instability.
\textbf{(a)} On USPTO-50K, the reproduced Graph2Edits baseline ranks the ground-truth reactant set first for $55.1\%$ of reactions and at ranks 2--10 for another $35.3\%$.
\textbf{(b)} On the validation split, top-1 action disagreement between two stochastic forward passes under teacher forcing is highest at the first two edit steps.}
\label{fig:motivation}
\end{figure}

Among existing single-step retrosynthesis approaches, graph-edit models~\citep{sacha2021molecule,zhong2023retrosynthesis,yang2025kgcl,ye2025semi} have emerged as competitive methods. They formulate retrosynthesis as autoregressive sequences of explicit atom-, bond-, or motif-level operations applied to the product graph, making intermediate actions and graph states available for step-level analysis. 
However, graph-edit models are typically trained with teacher-forced per-step supervision, whereas inference ranks complete trajectories whose scores accumulate across edit steps during beam search. This mismatch between stepwise training and trajectory-level decoding may affect the ranking of recorded ground-truth reactants. 

To quantify the extent of this ranking discrepancy, we evaluate two graph-edit models, Graph2Edits~\citep{zhong2023retrosynthesis} and MEGAN~\citep{sacha2021molecule}, on USPTO-50K. As shown in Figure~\ref{fig:motivation}(a), the Graph2Edits baseline achieves $55.1\%$ top-1 and $90.4\%$ top-10 accuracy, with the recorded ground-truth reactants appearing at ranks 2--10 for $35.3\%$ of reactions under the reaction-class-unknown setting. MEGAN exhibits the same pattern, with top-1 and top-10 accuracies of $48.1\%$ and $86.1\%$, respectively. We refer to this discrepancy between beam-level coverage and top-1 accuracy as the \emph{generation--ranking gap}. To investigate this gap, we examine three factors that may affect trajectory ranking. \emph{(i) Length bias.} Because trajectory scores accumulate non-positive log-probabilities across edit steps, longer trajectories may be ranked below shorter alternatives even when their individual edits are predicted confidently. \emph{(ii) Prediction instability.} Independent dropout perturbations reveal substantial disagreement at early teacher-forced edit steps (Figure~\ref{fig:motivation}(b)), suggesting that step-level predictions are sensitive to stochastic variation. During autoregressive decoding, such early differences can propagate to subsequent graph states. \emph{(iii) Objective mismatch.} Per-step cross-entropy optimizes classification of the recorded gold edit at each teacher-forced state but neither explicitly separates it from high-probability alternatives that affect local beam ordering nor accounts for the accumulated score of the complete trajectory.

\begin{figure*}[t]
\centering
\includegraphics[width=\textwidth]{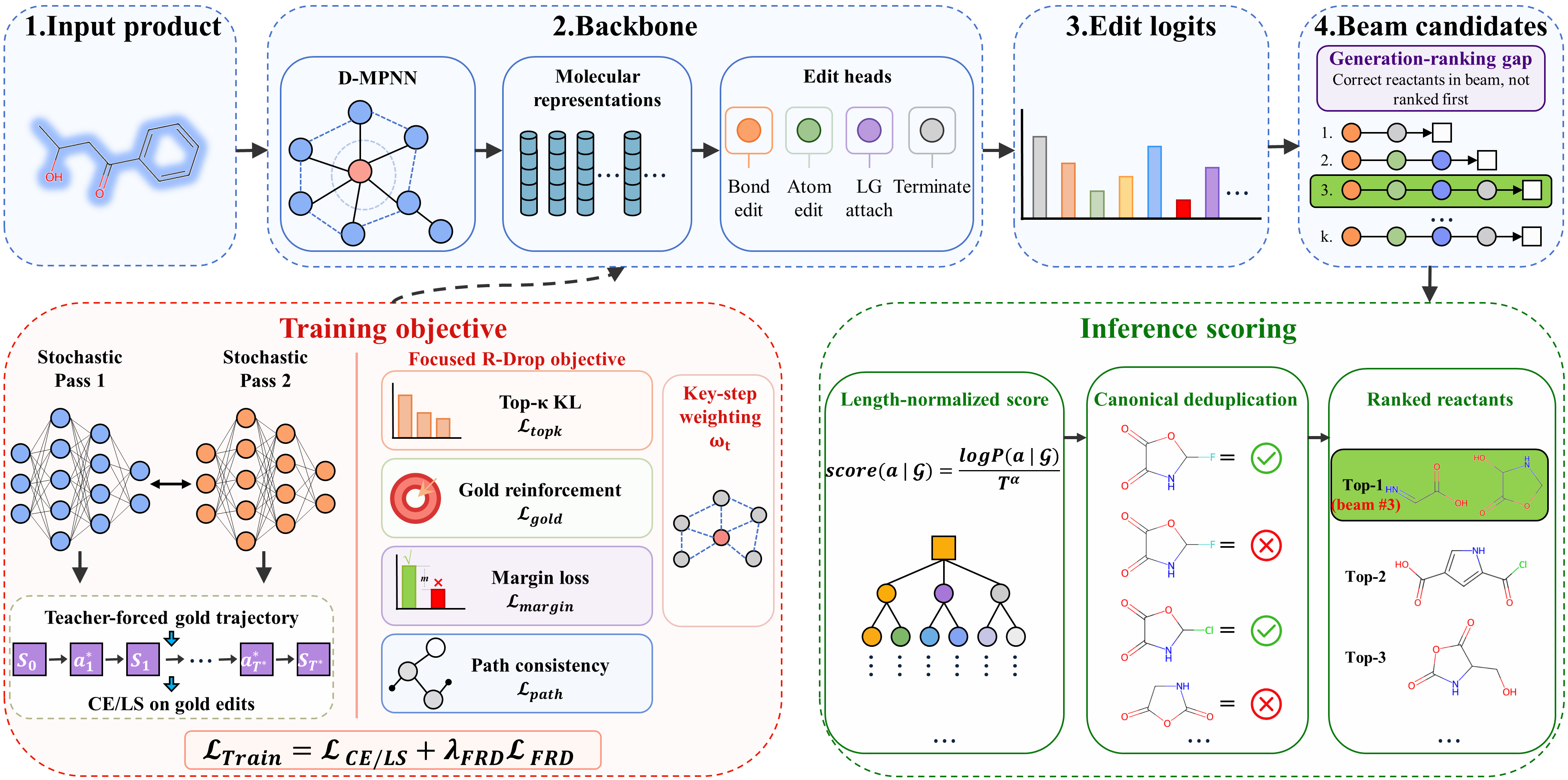}
\caption{\textbf{Overall framework of FoRD.}
FoRD uses a two-view training objective and length-normalized beam search with canonical deduplication, retaining the highest-scoring trajectory for each unique reactant set.
D-MPNN: directed message passing neural network; LG: leaving group; CE/LS: label-smoothed cross-entropy.}
\label{fig:framework}
\end{figure*}

Although post-hoc reranking can reorder a fixed candidate pool to address the \emph{generation--ranking gap}, it cannot modify the action distributions or trajectory scores used to construct that pool~\citep{lin2022improving,li2023retroranker,schwaller2020predicting,kim2021valid}. We therefore propose FoRD, a ranking-aware training-and-decoding framework centered on the Focused R-Drop objective, as illustrated in Figure~\ref{fig:framework}. Optional backbone-specific weighting emphasizes selected key edit steps. At inference, length-normalized decoding mitigates length bias, while canonical deduplication removes equivalent predictions.
Our contributions are as follows:
\par
(1) We quantify the \emph{generation--ranking gap} in graph-edit retrosynthesis and analyze how trajectory scoring, stochastic action instability, and the mismatch between stepwise training and trajectory-level decoding may affect the ranking of recorded ground-truth reactants.
\par
(2) We introduce FoRD, a ranking-aware training-and-decoding framework that combines the Focused R-Drop objective with length-normalized decoding to improve trajectory ranking within the generative model.
\par
(3) We evaluate FoRD on three backbones spanning graph-edit and sequence-based retrosynthesis under different reaction-class settings, demonstrate improvements in top-\(k\) accuracy, and analyze the results through ablations, paired significance tests, and rank-transition analysis.

\section{Related Work}
\subsection{Single-step retrosynthesis}
Single-step retrosynthesis methods are commonly grouped into template-based, template-free, and semi-template approaches. Template-based methods apply explicit reaction rules and depend on template representation, extraction, and coverage~\citep{shee2024site,zhang2026pathway}. 
Template-free methods generate reactants as molecular strings or graphs and learn chemically valid and plausible transformations from data~\citep{zeng2024ualign,han2024retrosynthesis,li2025retromoe,wang2026enhancing,igashov2024retrobridge,qiao2025advancing}.
Semi-template methods introduce structured intermediates such as reaction centers and synthons, decomposing retrosynthesis into multiple stages in which errors in intermediate prediction may propagate to reactant completion~\citep{zhao2025single,sun2025gdiffretro}.

Depending on whether explicit structured intermediates are introduced, graph-edit models are commonly categorized as template-free or semi-template. They formulate retrosynthesis as an autoregressive sequence of atom-, bond-, or motif-level operations applied to the product graph~\citep{sacha2021molecule,zhong2023retrosynthesis,yang2025kgcl,ye2025semi}. 
These models are generally trained with teacher-forced per-step supervision, whereas beam search ranks complete reactant candidates using scores accumulated over the edit trajectory.
Because each edit changes the intermediate graph and the subsequent action space, instability or misranking at an early step can propagate through later states. Consequently, accurate local edit prediction and high beam coverage do not necessarily ensure that the recorded ground-truth reactants are ranked first.

\subsection{Consistency regularization and ranking-aware training}
Consistency regularization improves predictive stability under stochastic perturbations. R-Drop encourages full-vocabulary agreement by aligning the two dropout views over the complete set of actions scored at each step~\citep{liang2021r}, while LR-Drop extends agreement to intermediate representations and attention distributions~\citep{ni2024layer}. Label smoothing softens the supervised target and reduces overconfidence~\citep{szegedy2016rethinking}. Full-vocabulary alignment includes low-probability actions and may dilute the consistency signal on high-probability alternatives that affect beam ordering. Moreover, two stochastic views can agree while assigning a higher score to the same incorrect action, so consistency alone does not guarantee that the gold action outranks its strongest competitor at each step. Sequence-level objectives incorporate complete outputs through expected risk, sampled rewards, unlikelihood penalties, or beam-aware training~\citep{shen2016minimum,rennie2017self,welleck2019neural,wiseman2016sequence}, but commonly require sampled hypotheses, task-specific rewards, or beam-dependent optimization and do not explicitly exploit the state-dependent action structure of graph-edit retrosynthesis. 
FoRD focuses cross-view consistency on the gold action and high-probability competitors and supplements it with gold-action reinforcement, a local ranking margin, and gold-path score alignment.

\subsection{Decoding, length normalization, and reranking}
Locally normalized generation models can favor shorter hypotheses because candidate scores accumulate token- or action-level log-probabilities, motivating length normalization and beam-search rescoring~\citep{wu2016google,murray2018correcting,yang2018breaking}. Length normalization can mitigate this decoding bias but does not by itself change the learned action distributions or improve step-level prediction stability. Retrosynthesis-specific reranking methods use learned energy scores, predicted reaction changes, or round-trip agreement to reorder generated candidates~\citep{lin2022improving,li2023retroranker,schwaller2020predicting}. Post-hoc reranking is limited to the initial candidate pool. Forward--backward consistency has also been incorporated during training~\citep{kim2021valid}, but it primarily enforces agreement between reaction directions rather than addressing competition among graph-edit actions or accumulated trajectory ranking. FoRD combines ranking-oriented training with length-normalized scoring during beam construction, changing candidate scores and beam contents rather than reordering a fixed final pool.

\section{Method}
\subsection{Problem Setup}
Given a target product represented as a molecular graph $\mathcal{G}$, single-step retrosynthesis aims to predict a ranked list of candidate reactant sets. A graph-edit model generates each candidate by applying an action sequence $\mathbf{a}=(a_1,\ldots,a_T)$ to the product graph. Let $S_0=\mathcal{G}$ and let $S_t$ denote the graph state after action $a_t$. At step $t$, given the current state $S_{t-1}$, the model assigns action $a_t$ a conditional probability $P(a_t\mid\mathcal{G},\mathbf{a}_{<t})$, where $\mathbf{a}_{<t}=(a_1,\ldots,a_{t-1})$. The action set $\mathcal{A}_t$ contains the actions scored by the backbone at that state, such as bond edits, atom edits, leaving-group attachments, and termination. An edit updates the graph for the next step; termination ends the sequence and yields a candidate reactant set from the connected components of the final graph.

The probability of an action sequence is $P(\mathbf{a}\mid\mathcal{G})=\prod_{t=1}^{T}P(a_t\mid\mathcal{G},\mathbf{a}_{<t})$, where $T$ is the number of actions and includes termination for a completed trajectory. During training, teacher forcing supplies the recorded action prefix at each step. We denote the recorded gold trajectory by $\mathbf{a}^\star=(a_1^\star,\ldots,a_{T^\star}^\star)$, where $a_t^\star$ is the recorded action at step $t$. Its length $T^\star$ includes the termination action.

\subsection{Overall Framework of FoRD}
Figure~\ref{fig:framework} illustrates the overall framework of FoRD.
(1) The target product is represented as a molecular graph $\mathcal{G}$.
(2) At step $t$, the illustrated backbone uses a directed message passing neural network (D-MPNN) to encode the current graph $S_{t-1}$ and combines the resulting atom features with the previous atom states. Bond representations concatenate the features of their endpoint atoms, and the graph representation sums the atom features. Three multilayer perceptron heads score the four action types shown in the figure: one for bond edits, one shared by atom edits and leaving-group attachments, and one for termination.
(3) The outputs of the prediction heads are concatenated into a logit vector $\mathbf{z}_t$. Applying softmax gives the probability vector $\mathbf{P}_t=\operatorname{softmax}(\mathbf{z}_t)$ over the action set $\mathcal{A}_t$.
(4) Beam search selects actions based on these probabilities and applies the selected edits to update the graph along each path. Completed edit trajectories yield candidate reactant sets.

FoRD addresses candidate ranking at both training and inference. During training, two forward passes with independent dropout masks produce two prediction views of the same teacher-forced gold trajectory. FoRD combines label-smoothed supervision with Focused R-Drop to encourage agreement on competitive actions, favor the gold action, and stabilize gold-trajectory scores. During inference, FoRD uses length-normalized scores to prune beam paths and rank completed trajectories. For each canonical reactant set, it keeps the highest-scoring trajectory.

\subsection{Training Objective}
\label{sec:ford}

For each training reaction, the same backbone performs two stochastic forward passes along the same teacher-forced gold trajectory, using an independent dropout mask for each pass. In the illustrated backbone, dropout randomly zeros elements of the encoder's message tensors and hidden activations in the prediction heads. Each pass produces one prediction view.

At step $t$, view $i\in\{1,2\}$ produces a logit vector $\mathbf{z}_t^{(i)}\in\mathbb{R}^{|\mathcal{A}_t|}$. Applying softmax to this vector gives the probability vector $\mathbf{P}_t^{(i)}=\operatorname{softmax}(\mathbf{z}_t^{(i)})$ over the action set $\mathcal{A}_t$. For each action $a\in\mathcal{A}_t$, $z_t^{(i)}(a)$ and $P_t^{(i)}(a)$ denote the corresponding scalar logit and probability, respectively.

The complete training objective is
\begin{equation}
\mathcal{L}_{\mathrm{Train}}
=
\mathcal{L}_{\mathrm{CE/LS}}
+
\lambda_{\mathrm{FRD}}\mathcal{L}_{\mathrm{FRD}},
\label{eq:ford_training}
\end{equation}
where $\mathcal{L}_{\mathrm{CE/LS}}$ is the label-smoothed supervised loss, $\mathcal{L}_{\mathrm{FRD}}$ is the Focused R-Drop loss, and $\lambda_{\mathrm{FRD}}\geq 0$ controls its contribution to the training objective. Full-vocabulary agreement includes many low-probability actions and can leave both views favoring the same incorrect edit. Focused R-Drop combines agreement on competitive actions with supervision that favors the gold action and stabilizes the gold trajectory score:
\begin{equation}
\mathcal{L}_{\mathrm{FRD}}
=
\lambda_1\mathcal{L}_{\mathrm{topk}}
+
\lambda_2\mathcal{L}_{\mathrm{gold}}
+
\lambda_3\mathcal{L}_{\mathrm{margin}}
+
\lambda_4\mathcal{L}_{\mathrm{path}}.
\label{eq:ford_components}
\end{equation}
Here, $\mathcal{L}_{\mathrm{topk}}$ is the focused Kullback--Leibler (KL) loss for agreement on selected actions, and $\mathcal{L}_{\mathrm{gold}}$ is the gold-action reinforcement loss for increasing the ground-truth action probability.
$\mathcal{L}_{\mathrm{margin}}$ is the local margin ranking loss for separating the ground-truth action from its strongest non-gold competitor, and $\mathcal{L}_{\mathrm{path}}$ is the path consistency loss for aligning ground-truth trajectory scores across the two views.
The coefficients $\lambda_1,\ldots,\lambda_4$ are the nonnegative weights.

\paragraph{Label-smoothed supervision.}

The first view provides the supervised loss:
\begin{equation}
\mathcal{L}_{\mathrm{CE/LS}}
=
\frac{1}{T^\star}
\sum_{t=1}^{T^\star}
\mathrm{CE}_{\varepsilon}
\bigl(\mathbf{P}_t^{(1)},a_t^\star\bigr),
\end{equation}
where $\mathrm{CE}_{\varepsilon}$ denotes cross-entropy with label smoothing and $\varepsilon$ is the smoothing factor. The four Focused R-Drop terms use both views.

\paragraph{Key-step weighting.}
Let $\mathcal{K}$ be the set of key step indices in the recorded trajectory. We assign each step a weight
\begin{equation}
\omega_t
=
\begin{cases}
1+\beta, & t\in\mathcal{K},\\
1, & t\notin\mathcal{K}.
\end{cases}
\end{equation}
Here, $\beta\geq 0$ controls the extra weight on key steps.
The choice of $\mathcal{K}$ depends on the backbone.
If no key steps are designated, $\mathcal{K}=\varnothing$ and all steps receive unit weight.
The weights apply to $\mathcal{L}_{\mathrm{topk}}$, $\mathcal{L}_{\mathrm{gold}}$, and $\mathcal{L}_{\mathrm{margin}}$.
Each term is averaged over $T^\star$ steps, so key-step weighting changes both the relative emphasis on selected steps and the overall scale of these terms.

\paragraph{Focused top-$\kappa$ KL.}
Let $\operatorname{Top}_{\kappa}(\mathbf{P}_t^{(i)})$ select the $\kappa$ highest-probability actions in view $i$, or all actions if fewer than $\kappa$ are available. The focused action set $\mathcal{F}_t$ used to compute the KL loss at step $t$ is
\begin{equation}
\mathcal{F}_t
=
\operatorname{Top}_{\kappa}(\mathbf{P}_t^{(1)})
\cup
\operatorname{Top}_{\kappa}(\mathbf{P}_t^{(2)})
\cup
\{a_t^\star\}.
\end{equation}
Taking the union retains strong competitors from either view, and explicitly including $a_t^\star$ retains the gold action even when neither view ranks it among its top $\kappa$. Within $\mathcal{F}_t$, the two distributions are computed as
\begin{equation}
\widetilde{\mathbf{P}}_t^{(i)}
=
\operatorname{softmax}
\left(
\frac{\mathbf{z}_{t,\mathcal{F}_t}^{(i)}}{\tau}
\right),
\end{equation}
where $\mathbf{z}_{t,\mathcal{F}_t}^{(i)}$ is the logit vector restricted to $\mathcal{F}_t$ and $\tau>0$ is the shared temperature. To align the two views on the selected actions, we minimize their symmetric KL divergence:
\begin{equation}
\begin{aligned}
\mathcal{L}_{\mathrm{topk}}
&=
\frac{\tau^2}{2T^\star}
\sum_{t=1}^{T^\star}\omega_t
\Big[
\mathrm{KL}\big(\widetilde{\mathbf{P}}_t^{(1)}
\| \widetilde{\mathbf{P}}_t^{(2)}\big)\\
&\quad+
\mathrm{KL}\big(\widetilde{\mathbf{P}}_t^{(2)}
\| \widetilde{\mathbf{P}}_t^{(1)}\big)
\Big].
\end{aligned}
\end{equation}
Only the focused KL term restricts the action set to $\mathcal{F}_t$. The predictive distributions $\mathbf{P}_t^{(i)}$ are normalized over the full action set $\mathcal{A}_t$.

\paragraph{Gold reinforcement.}
To strengthen support for the recorded action in both views, we minimize
\begin{equation}
\mathcal{L}_{\mathrm{gold}}
=
-\frac{1}{2T^\star}
\sum_{t=1}^{T^\star}\omega_t
\Big[
\log P_t^{(1)}(a_t^\star)
+
\log P_t^{(2)}(a_t^\star)
\Big].
\end{equation}

\paragraph{Margin loss.}
For margin ranking, the score $s_t(a)$ of action $a$ is the mean of its temperature-scaled logits:
\begin{equation}
s_t(a)
=
\frac{z_t^{(1)}(a)+z_t^{(2)}(a)}{2\tau}.
\end{equation}
Let $s_t^{\mathrm{gold}}=s_t(a_t^\star)$ and let
$s_t^{\mathrm{wrong}}=\max_{a\in\mathcal{A}_t\setminus\{a_t^\star\}}s_t(a)$
be the score of the strongest non-gold action. We encourage the gold action to exceed this competitor by a margin $m>0$:
\begin{equation}
\mathcal{L}_{\mathrm{margin}}
=
\frac{1}{T^\star}
\sum_{t=1}^{T^\star}\omega_t
\max\big(0,\;s_t^{\mathrm{wrong}}-s_t^{\mathrm{gold}}+m\big).
\end{equation}

\paragraph{Path consistency.}
We also encourage both views to assign similar scores to the same recorded gold trajectory. Let $S_{\mathrm{path}}^{(i)}$ be its length-normalized log-probability in view $i$. Then
\begin{equation}
\begin{aligned}
S_{\mathrm{path}}^{(i)}
&=
\frac{1}{(T^\star)^\gamma}
\sum_{t=1}^{T^\star}\log P_t^{(i)}(a_t^\star),\\
\mathcal{L}_{\mathrm{path}}
&=
\big(S_{\mathrm{path}}^{(1)}-S_{\mathrm{path}}^{(2)}\big)^2.
\end{aligned}
\label{eq:path_consistency}
\end{equation}
The exponent $\gamma\geq 0$ controls how trajectory length scales this training term. Path consistency is applied once per gold trajectory and does not use $\omega_t$.

\begin{table*}[!t]
\centering
{\small
\setlength{\tabcolsep}{3.0pt}
\begin{tabular}{@{}clcccccccc@{}}
\toprule
\multirow[c]{2}{*}{Category} & \multicolumn{1}{c}{\multirow[c]{2}{*}{Model}} & \multicolumn{4}{c}{Reaction class unknown} & \multicolumn{4}{c}{Reaction class known} \\
\cmidrule(lr){3-6} \cmidrule(lr){7-10}
& & Top-1 & Top-3 & Top-5 & Top-10 & Top-1 & Top-3 & Top-5 & Top-10 \\
\midrule
\multirow[c]{5}{*}{\shortstack[c]{Template-Based\\Methods}}
& GLN~\cite{dai2019retrosynthesis} & 52.5 & 69.0 & 75.6 & 83.7 & 64.2 & 79.1 & 85.2 & 90.0 \\
& LocalRetro~\cite{chen2021deep} & 53.4 & 77.5 & 85.9 & \second{92.4} & 63.9 & 86.8 & 92.4 & \second{96.3} \\
& MHNreact~\cite{seidl2022improving} & 50.5 & 73.9 & 81.0 & 87.9 & -- & -- & -- & -- \\
& RetroComposer~\cite{yan2022retrocomposer} & 54.5 & 77.2 & 83.2 & 87.7 & 65.9 & 85.8 & 89.5 & 91.5 \\
& RetroKNN~\cite{xie2023retrosynthesis} & \second{57.2} & \second{78.9} & \second{86.4} & \best{92.7} & 66.7 & \second{88.2} & \second{93.6} & \best{96.6} \\
\midrule
\multirow[c]{9}{*}{\shortstack[c]{Template-Free\\Methods}}
& SCROP~\cite{zheng2019predicting} & 43.7 & 60.0 & 65.2 & 68.7 & 59.0 & 74.8 & 78.1 & 81.1 \\
& GTA~\cite{seo2021gta} & 51.1 & 67.6 & 74.8 & 81.6 & -- & -- & -- & -- \\
& Dual-TF~\cite{sun2021towards} & 53.6 & 70.7 & 74.6 & 77.0 & 65.7 & 81.9 & 84.7 & 85.9 \\
& Graph2SMILES~\cite{tu2022permutation} & 52.9 & 66.5 & 70.0 & 72.9 & -- & -- & -- & -- \\
& Retroformer~\cite{wan2022retroformer} & 53.2 & 71.1 & 76.6 & 82.1 & 64.0 & 82.5 & 86.7 & 90.2 \\
& NAG2G~\cite{yao2024node} & 55.1 & 76.9 & 83.4 & 89.9 & 67.2 & 86.4 & 90.5 & 93.8 \\
& RetroBridge~\cite{igashov2024retrobridge} & 50.8 & 74.1 & 80.6 & 85.6 & -- & -- & -- & -- \\
& UAlign~\cite{zeng2024ualign} & 53.5 & 77.3 & 84.6 & 90.5 & 66.4 & 86.7 & 91.5 & 95.0 \\
& RetroMoE~\cite{li2025retromoe} & 54.8 & 76.7 & 83.4 & 89.3 & 66.7 & 86.5 & 91.3 & 94.4 \\
\midrule
\multirow[c]{9}{*}{\shortstack[c]{Semi-Template-\\Based Methods}}
& G2G~\cite{shi2020graph} & 48.9 & 67.6 & 72.5 & 75.5 & 61.0 & 81.3 & 86.0 & 88.7 \\
& RetroXpert~\cite{yan2020retroxpert} & 50.4 & 61.1 & 62.3 & 63.4 & 62.1 & 75.8 & 78.5 & 80.9 \\
& RetroPrime~\cite{wang2021retroprime} & 51.4 & 70.8 & 74.0 & 76.1 & 64.8 & 81.6 & 85.0 & 86.9 \\
& MEGAN$^{\ddagger}$~\cite{sacha2021molecule} & 48.1 & 70.7 & 78.4 & 86.1 & 60.7 & 82.0 & 87.5 & 91.6 \\
& GraphRetro~\cite{somnath2021learning} & 53.7 & 68.3 & 72.2 & 75.5 & 63.9 & 81.5 & 85.2 & 88.1 \\
& G2Retro~\cite{chen2023g} & 54.1 & 74.1 & 81.2 & 86.7 & 63.6 & 83.6 & 88.4 & 91.5 \\
& Graph2Edits$^{\ddagger}$~\cite{zhong2023retrosynthesis} & 55.1 & 77.4 & 84.0 & 90.4 & 67.1 & 87.5 & 91.5 & 93.8 \\
& KGCL$^{\dagger}$~\cite{yang2025kgcl} & 56.3 & 78.1 & 85.4 & 91.3 & \best{68.7} & 87.9 & 92.0 & 94.5 \\
& \textbf{FoRD (Ours)} & \best{58.0} & \best{79.9} & \best{86.9} & 92.2 & \second{68.6} & \best{89.3} & \best{93.8} & 96.1 \\
\bottomrule
\end{tabular}
}
\caption{Top-$k$ exact-match accuracy (\%) on USPTO-50K under single-input inference. \best{Bold} and \second{underline} mark the best and second-best results in each column; $^{\dagger}$ denotes external chemical knowledge or auxiliary contrastive learning, and $^{\ddagger}$ denotes our reproduction. FoRD uses the Graph2Edits backbone.}
\label{tab:main}
\end{table*}

\subsection{Inference}
\label{sec:lp}
An unnormalized trajectory score sums the log-probabilities of its actions. Because each term is non-positive, adding actions may reduce it and bias beam search toward shorter trajectories. FoRD scores each partial or completed path as
\begin{equation}
\mathrm{score}(\mathbf{a}\mid\mathcal{G})
=
\frac{\log P(\mathbf{a}\mid\mathcal{G})}{T^\alpha},
\label{eq:length_normalized_score}
\end{equation}
where $T$ is the current path length and includes termination for completed paths. The inference exponent $\alpha\geq 0$ controls the effect of length on comparisons between candidate paths. Setting $\alpha=0$ recovers the unnormalized log-probability.

At each iteration, beam search expands unfinished paths and combines the new extensions with previously completed paths. It retains the highest-scoring paths up to the beam width using the same length-normalized score for both groups. Search stops when all retained paths are complete or the maximum number of steps is reached. We then canonicalize the reactant sets of the completed paths, retain only the highest-scoring trajectory for each set, and rank the unique sets by that score.

\section{Experiments}

To evaluate FoRD's overall effectiveness, cross-backbone applicability, and ranking behavior, we compare it with prior methods, analyze fixed-candidate reranking, and conduct component ablations and qualitative case studies. 

\subsection{Experimental Setup}
\paragraph{Dataset and metrics.}
We evaluate on USPTO-50K~\citep{schneider2016s,liu2017retrosynthetic}, the standard single-step retrosynthesis benchmark with $\sim$40k/5k/5k train/valid/test reactions. We report results in both the reaction-class-unknown and reaction-class-known settings, where the latter provides the annotated reaction class as an additional model input. Single-input inference uses one product representation per reaction, without test-time input augmentation or multi-input aggregation. A prediction is correct when the canonicalized predicted and ground-truth reactant sets match exactly; we report top-$k$ exact-match accuracy for $k\in\{1,3,5,10\}$.

\paragraph{Backbones and baselines.}
We evaluate FoRD on two graph-edit backbones, Graph2Edits~\citep{zhong2023retrosynthesis} and MEGAN~\citep{sacha2021molecule}, and the sequence-to-sequence backbone R-SMILES~\citep{zhong2022root}. Graph2Edits and MEGAN expose explicit edit trajectories and intermediate graph states, whereas R-SMILES provides a sequence-based setting for evaluating transfer beyond graph-edit decoding. For each backbone, we compare the reproduced baseline with its FoRD variant using identical data splits and backbone-specific protocols. We compare with the methods in Table~\ref{tab:main} under the standard USPTO-50K protocol.

\paragraph{Implementation details.}
We train Graph2Edits and MEGAN for $200$ epochs with Adam~\citep{kingma2015adam}. Both use a beam width of $10$ and consider up to $10$ actions per unfinished path at each step. We select checkpoints and decoding hyperparameters on the validation set. FoRD upweights the first edit in Graph2Edits and edits that first visit an edited atom in MEGAN. R-SMILES uses unit weights throughout. See the Supplementary Material for details.

\subsection{Main Results}
\label{sec:main}
Table~\ref{tab:main} compares FoRD with existing single-step retrosynthesis methods under single-input inference. Without reaction-class information, FoRD achieves $58.0\%$ top-1 accuracy, exceeding RetroKNN ($57.2\%$), and leads the listed methods in top-3 ($79.9\%$) and top-5 ($86.9\%$) accuracy. With reaction-class information, FoRD achieves $68.6\%$ top-1 accuracy, marginally below the knowledge-augmented KGCL ($68.7\%$), while outperforming KGCL in top-3 ($89.3\%$) and top-5 ($93.8\%$) accuracy. The smaller top-1 gain over Graph2Edits with reaction-class information ($1.5$ versus $2.9$ percentage points) is consistent with class labels reducing some action ambiguity. 

\begin{table}[!t]
\centering
\small
\setlength{\tabcolsep}{4pt}
\begin{tabular}{llcccc}
\toprule
Backbone & Method & Top-1 & Top-3 & Top-5 & Top-10 \\
\midrule
\multicolumn{6}{l}{\emph{Reaction class unknown}}\\
Graph2Edits & baseline & 55.1 & 77.4 & 84.0 & 90.4 \\
Graph2Edits & \textbf{FoRD} & \textbf{58.0} & \textbf{79.9} & \textbf{86.9} & \textbf{92.2} \\
MEGAN & baseline & 48.1 & 70.7 & 78.4 & 86.1 \\
MEGAN & \textbf{FoRD} & \textbf{52.1} & \textbf{75.5} & \textbf{83.4} & \textbf{89.9} \\
R-SMILES & baseline & 56.3 & 79.1 & 85.6 & 90.6 \\
R-SMILES & \textbf{FoRD} & \textbf{57.1} & \textbf{79.3} & \textbf{85.8} & \textbf{90.9} \\
\midrule
\multicolumn{6}{l}{\emph{Reaction class known}}\\
Graph2Edits & baseline & 67.1 & 87.5 & 91.5 & 93.8 \\
Graph2Edits & \textbf{FoRD} & \textbf{68.6} & \textbf{89.3} & \textbf{93.8} & \textbf{96.1} \\
\bottomrule
\end{tabular}
\caption{Top-$k$ exact-match accuracy (\%) on USPTO-50K. Within each backbone, the baseline and FoRD use the same inference protocol. Graph-edit models use one product graph; R-SMILES uses $20$ randomized SMILES per product and aggregates candidates by rank.}
\label{tab:backbones}
\end{table}

Table~\ref{tab:backbones} evaluates FoRD across two graph-edit backbones and one sequence-based backbone. FoRD improves top-1 accuracy by $2.9$ percentage points on Graph2Edits ($55.1\!\rightarrow\!58.0$) and $4.0$ points on MEGAN ($48.1\!\rightarrow\!52.1$), with gains from top-3 through top-10. The gain on R-SMILES is smaller, at $0.8$ percentage points ($56.3\!\rightarrow\!57.1$). This pattern is consistent with FoRD's action-structured design: Graph2Edits and MEGAN expose explicit edit trajectories and support backbone-specific key-step weighting, whereas R-SMILES uses token-level focused consistency and path alignment without key-step weighting. The results therefore indicate transfer across generation paradigms, with larger observed gains on graph-edit decoding.

On $5{,}004$ paired Graph2Edits test reactions, FoRD corrects $461$ baseline top-1 errors while introducing $316$ regressions (McNemar $p=2.21\times10^{-7}$). Of these corrections, $449$ promote ground-truth reactants from baseline ranks 2--10 to rank~1, while top-10 accuracy increases from $90.4\%$ to $92.2\%$, indicating gains in both ranking and coverage. With the beam width and the per-path expansion limit both set to $50$, mean reciprocal rank at 10 (MRR@10) improves from $0.6740$ to $0.7018$. On USPTO-50K, strict round-trip top-1 accuracy increases from $79.46\%$ to $81.41\%$ under the same forward prediction model. Training takes $1.9\times$ the time and approximately $2\times$ the memory, with comparable decoding time. 
The Supplementary Material reports results with augmented or multi-input inference, details of the round-trip evaluation, and additional statistical, robustness, and calibration analyses.

\begin{table}[!t]
\centering
\small
\setlength{\tabcolsep}{4pt}
\begin{tabular}{@{}lcc@{}}
\toprule
Method & Top-1 & Top-10 \\
\midrule
Original beam ranking & 55.1 & 90.4 \\
Length-normalized reranking & 55.1 & 90.4 \\
Logistic reranker & 55.1 & 90.4 \\
Logistic + normalized score & 55.0 & 90.4 \\
\midrule
FoRD & \textbf{58.0} & \textbf{92.2} \\
\bottomrule
\end{tabular}
\caption{Top-1 and top-10 exact-match accuracy (\%) for fixed-pool reranking baselines and FoRD on Graph2Edits under the reaction-class-unknown setting. All post-hoc baselines reorder the same canonically deduplicated beam of at most ten candidates per reaction.}
\label{tab:reranking}
\end{table}

\subsection{Comparison with Fixed-Candidate Reranking}

To determine whether FoRD's gains can be reproduced by post-hoc reordering of a fixed baseline beam, Table~\ref{tab:reranking} evaluates length normalization, a validation-trained logistic reranker using rank and trajectory-score features, and its interpolation with the normalized beam score.

Fixed-pool variants obtain $55.0$--$55.1\%$ top-1 accuracy, while top-10 accuracy remains $90.4\%$. FoRD reaches $58.0\%$ top-1 and $92.2\%$ top-10 accuracy, showing that the fixed-pool rerankers do not reproduce its gains on this pool.

\begin{figure*}[!t]
\centering
\includegraphics[width=\textwidth]{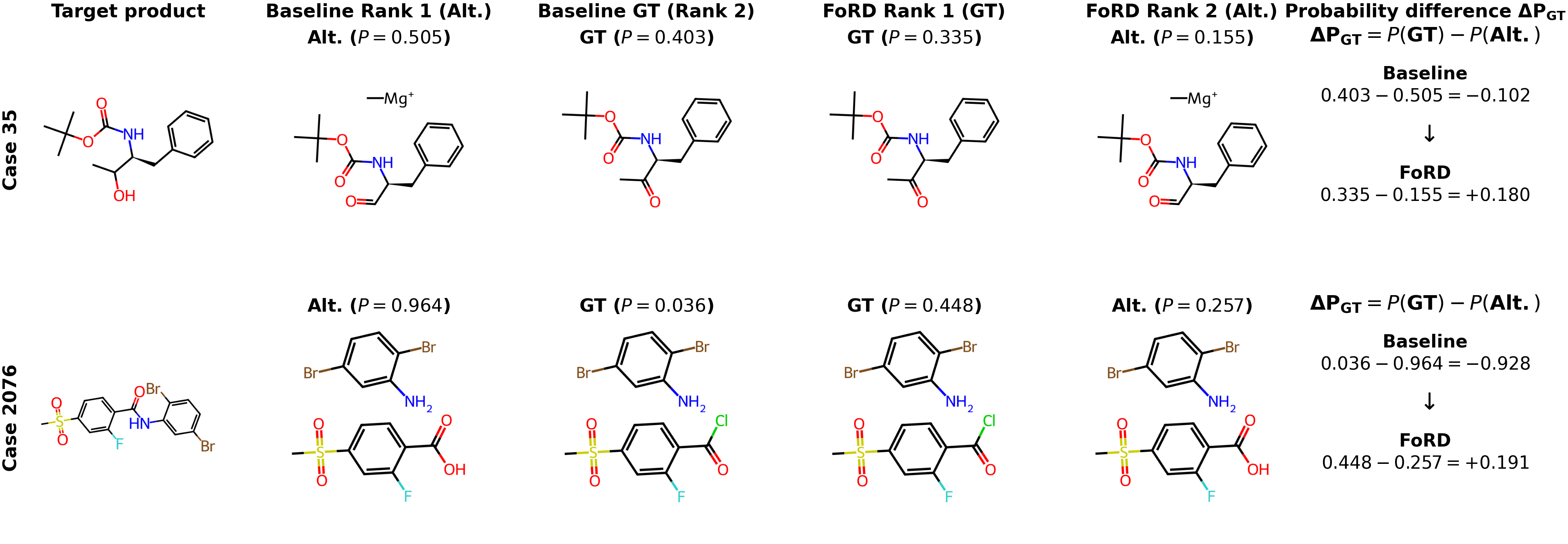}
\caption{\textbf{Representative corrections of the generation--ranking gap.} Each row shows the target product, the baseline rank-1 non-GT alternative, the recorded ground-truth reactants ranked second by the baseline, the ground-truth reactants promoted to rank~1 by FoRD, and the highest-scoring non-GT alternative under FoRD. GT and Alt.\ denote the recorded ground-truth reactants and the highest-scoring non-GT candidate, respectively. The rightmost column reports $\Delta P_{\mathrm{GT}}=P(\mathrm{GT})-P(\mathrm{Alt.})$. Displayed values are raw trajectory probabilities, while candidate ranks follow the decoding scores.}
\label{fig:case}
\end{figure*}

\subsection{Ablation Study}

\begin{table}[!t]
\centering
\small
\begin{tabular}{@{}lcc@{}}
\toprule
Configuration & Top-1 & $\Delta$ \\
\midrule
Baseline & 55.1 & -- \\
\;+ Label-smoothed supervision & 56.0 & +0.9 \\
\;+ Length-normalized decoding & 56.8 & +1.7 \\
\;+ Focused R-Drop objective (all terms) & \textbf{58.0} & \textbf{+2.9} \\
\bottomrule
\end{tabular}
\caption{Cumulative ablation under the reaction-class-unknown setting.
$\Delta$ denotes the gain over the baseline in percentage points.
$\alpha=0$ for the first two rows and is selected on the validation set for the last two.
The final row adds the complete Focused R-Drop objective and enables key-step weighting.}
\label{tab:cumulative}
\end{table}

Table~\ref{tab:cumulative} shows that label-smoothed supervision improves top-1 accuracy from $55.1\%$ to $56.0\%$. Applying length normalization during beam construction raises it to $56.8\%$. This differs from the post-hoc reranking in Table~\ref{tab:reranking}. Adding the complete Focused R-Drop objective and enabling key-step weighting raise accuracy by a further $1.2$ percentage points to $58.0\%$, an overall gain of $2.9$ percentage points. 

\begin{table}[!t]
\centering
\small
\begin{tabular}{lcc}
\toprule
Variant & Top-1 & $\Delta$ \\
\midrule
R-Drop & 56.4 & -1.6 \\
Focused R-Drop objective (all terms) & \textbf{58.0} & -- \\
\;-- w/o gold reinforcement & 57.0 & -1.0 \\
\;-- w/o margin loss & 56.5 & -1.5 \\
\;-- w/o path consistency & 57.1 & -0.9 \\
\;-- w/o key-step weighting ($\beta=0$) & 56.5 & -1.5 \\
\;-- top-$\kappa$ KL $\rightarrow$ full-vocab KL & 56.8 & -1.2 \\
\bottomrule
\end{tabular}
\caption{FoRD ablations and the R-Drop control under the reaction-class-unknown setting.
R-Drop uses $\varepsilon=\alpha=0$; FoRD and its ablations use $\alpha=0.1$. $\Delta$ is relative to the complete objective.}
\label{tab:component}
\end{table}

Table~\ref{tab:component} compares the R-Drop control with full FoRD and its component ablations. R-Drop uses full-vocabulary symmetric KL without label smoothing or length normalization, whereas the ``top-$\kappa$ KL $\rightarrow$ full-vocab KL'' variant retains the gold, margin, path, and key-step components and replaces only the focused KL term. Replacing focused KL reduces top-1 accuracy from $58.0\%$ to $56.8\%$, showing the benefit of concentrating cross-view consistency on competitive actions. Removing margin loss or key-step weighting reduces top-1 accuracy to $56.5\%$, the largest individual decrease among the evaluated components. Removing gold reinforcement or path consistency yields $57.0\%$ and $57.1\%$, respectively. These results suggest that margin ranking and key-step weighting are important under this configuration, while focused consistency, gold-action reinforcement, and path consistency provide complementary training signals. Extended top-$k$ ablations, hyperparameter selection, and sensitivity analyses are provided in the Supplementary Material.

\subsection{Case Studies of Ranking Corrections}

Figure~\ref{fig:case} shows two ranking reversals. For Case~35, the baseline assigns probabilities of $0.403$ and $0.505$ to the GT and Alt.\ candidates, respectively, yielding $\Delta P_{\mathrm{GT}}=-0.102$. FoRD reverses their ordering with probabilities of $0.335$ and $0.155$, yielding $\Delta P_{\mathrm{GT}}=+0.180$. The baseline favors an aldehyde--Grignard route, whereas FoRD promotes the recorded ketone-reduction precursor, illustrating a reversal between distinct disconnection strategies rather than duplicate molecular encodings. For Case~2076, $\Delta P_{\mathrm{GT}}$ changes from $-0.928$ under the baseline to $+0.191$ under FoRD.

In both cases, the baseline rank-1 alternative remains the highest-scoring non-GT candidate under FoRD but is demoted to rank~2, while the recorded ground-truth reactants are promoted to rank~1. These examples illustrate within-beam corrections of the generation--ranking gap rather than the generation of entirely new candidates. Under canonical exact-match evaluation, non-GT alternatives are counted as incorrect even when they may represent chemically plausible routes. Additional beam rankings and case studies are provided in the Supplementary Material.

\section{Conclusion}
We identified a substantial generation--ranking gap in graph-edit retrosynthesis: on the Graph2Edits baseline, the ground-truth reactants occur in the top-10 for $90.4\%$ of USPTO-50K reactions but rank first for only $55.1\%$. FoRD addresses this mismatch through ranking-aware two-view consistency, gold-action reinforcement, margin- and path-level losses, key-step weighting, and length-normalized decoding. Across graph-edit backbones, FoRD consistently improves top-1 accuracy, reaching $58.0\%$, the highest among the compared methods in the reaction-class-unknown setting without external chemical knowledge. Rank-transition and paired analyses further show that the gain arises from correcting ground-truth rankings within the beam and improving beam coverage. These results indicate that generation and ranking should be optimized jointly rather than treating ranking solely as a post-hoc stage. The gains on Graph2Edits and MEGAN further suggest that FoRD is not tied to a specific graph-edit architecture. Future work will evaluate FoRD across broader datasets and out-of-distribution settings and extend it to multi-step synthesis planning.

\section*{Acknowledgments}
This work was supported by the National Natural Science Foundation of China under Grants U22A2098 and 62676166; the Key Science and Technology Development Plan of Jilin Province under Grant 20240302078GX; and the Scientific and Technological Innovation Project of Changbaishan Laboratory, Jilin Province, under Grant CBS2026006-04.

\bibliography{Arxiv_FoRD_AAAI27}

\clearpage
\twocolumn[%
\begin{center}
{\LARGE\bfseries Supplementary Material\par}
\smallskip
{\large Bridging Generation and Ranking in Graph-Edit Retrosynthesis\par}
\end{center}
\medskip
]

\begingroup
\raggedbottom
\setcounter{table}{0}
\setcounter{figure}{0}
\setcounter{equation}{0}
\renewcommand{\thetable}{S\arabic{table}}
\renewcommand{\thefigure}{S\arabic{figure}}
\renewcommand{\theequation}{S\arabic{equation}}
\captionsetup{font=small,labelfont=bf,skip=2pt}
\setlength{\emergencystretch}{2em}

\section*{Implementation Details}
\subsection*{Data and Evaluation}
We use the USPTO-50K benchmark~\citep{schneider2016s,liu2017retrosynthetic}. Unless otherwise stated, the Graph2Edits analyses below use the reaction-class-unknown setting. In the reaction-class-known setting, the annotated class is an additional input. Top-$k$ exact-match accuracy is the fraction of reactions for which the recorded reactant set appears among the first $k$ distinct canonical predictions.

The released Graph2Edits split contains $40{,}008$ training, $5{,}001$ validation, and $5{,}007$ test reactions. Edit extraction retains $39{,}985$, $4{,}998$, and $5{,}004$, respectively. These counts precede training-batch construction, which excludes trajectories longer than nine actions. The three excluded test records require bond addition. All $5{,}004$ remaining reactions contribute to Graph2Edits top-$k$ accuracy, with prediction failures counted as misses. The action-level calibration subset is defined separately below.
\subsection*{Backbone Configurations and Training}
Graph2Edits~\citep{zhong2023retrosynthesis} uses a directed message passing neural network (D-MPNN) of depth $10$ and hidden size $256$. Three multilayer perceptron heads of hidden size $512$ score bond edits, atom-level actions, and termination. Atom edits and leaving-group attachments share the atom-level head. Dropout rates are $0.15$ for encoder messages and $0.2$ for hidden activations in the heads. We train for $200$ epochs with Adam~\citep{kingma2015adam}, an initial learning rate of $10^{-3}$, and a learning-rate scheduler that reduces the rate when validation accuracy plateaus.

MEGAN~\citep{sacha2021molecule} uses hidden size $1024$, six encoder and two decoder graph-convolution layers, eight attention heads, and dropout of $0.1$ in both the encoder and decoder. We train for $200$ epochs with Adam and an initial learning rate of $10^{-4}$.

For both graph-edit backbones, FoRD uses label smoothing with $\varepsilon=0.2$ and scales the Focused R-Drop objective by $\lambda_{\mathrm{FRD}}=1.0$. The weights $(\lambda_1,\lambda_2,\lambda_3,\lambda_4)=(1.0,0.3,0.3,0.3)$ correspond to focused Kullback--Leibler (KL) divergence, gold-action reinforcement, local margin ranking, and path consistency, respectively. We use a per-view selection budget $\kappa=8$, temperature $\tau=2.0$, margin $m=0.1$, key-step weight increment $\beta=2.0$, and training path-length exponent $\gamma=0.6$.

The Graph2Edits R-Drop control~\citep{liang2021r} uses full-vocabulary symmetric KL divergence with coefficient $\lambda_{\mathrm{KL}}=1.0$, no label smoothing ($\varepsilon=0$), and no decoding length normalization ($\alpha=0$). Here, $\alpha$ is the inference length-normalization exponent.

\begin{table}[!tbp]
\centering
\footnotesize
\setlength{\tabcolsep}{3pt}
\caption{Top-$k$ exact-match accuracy (\%) by beam width on USPTO-50K with reaction class unknown. We omit top-10 accuracy at $B=5$ because the beam contains at most five candidates.}
\label{tab:supp_beam_robustness}
\begin{tabular}{@{}llcccc@{}}
\toprule
Method & $B$ & Top-1 & Top-3 & Top-5 & Top-10 \\
\midrule
\multirow{3}{*}{Graph2Edits baseline}
& 5 & 55.1 & 77.4 & 83.7 & -- \\
& 10 & 55.1 & 77.4 & 84.0 & 90.4 \\
& 20 & 55.1 & 77.4 & 84.0 & 90.6 \\
\midrule
\multirow{3}{*}{FoRD}
& 5 & 58.0 & 79.9 & 86.5 & -- \\
& 10 & 58.0 & 79.9 & 86.9 & 92.2 \\
& 20 & 58.0 & 79.9 & 86.9 & 92.6 \\
\bottomrule
\end{tabular}
\end{table}

\begin{table}[!tbp]
\centering
\footnotesize
\setlength{\tabcolsep}{3pt}
\caption{Rank-sensitive performance on USPTO-50K under the reaction-class-unknown setting. The beam width and per-path expansion limit are both $50$.}
\label{tab:supp_rank_metrics}
\begin{tabular}{@{}lccc@{}}
\toprule
Method&MRR@10&MRR@50&Top-50 (\%)\\
\midrule
Graph2Edits baseline&0.6740&0.6773&96.1\\
FoRD&\textbf{0.7018}&\textbf{0.7045}&\textbf{97.4}\\
\bottomrule
\end{tabular}
\end{table}

Both graph-edit models use beam width $B=10$ and consider at most $10$ actions per unfinished path at each step. The maximum decoding lengths are $9$ for Graph2Edits and $16$ for MEGAN. For FoRD on Graph2Edits, validation top-1 exact-match accuracy selects $\alpha=0.1$ from $\{0.1,0.2,\ldots,1.0\}$. Table~\ref{tab:supp_beam_robustness} varies only $B$, whereas Table~\ref{tab:supp_rank_metrics} increases both search limits to $50$. Both analyses reuse the trained checkpoints.

Graph2Edits experiments and cost measurements use NVIDIA RTX 4090 GPUs. The controlled MEGAN key-step experiments use NVIDIA A100 GPUs with 80~GB of memory. All systems run Ubuntu.

For R-SMILES, we follow the original OpenNMT-py 2.2.0 implementation~\citep{zhong2022root} with a six-layer Transformer encoder and a six-layer Transformer decoder, model dimension $256$, feed-forward dimension $2048$, eight attention heads, and dropout and attention-dropout rates of $0.3$. The model is trained for $600{,}000$ steps with Adam using moment coefficients $(\beta_1,\beta_2)=(0.9,0.998)$, the Noam learning-rate schedule with $8{,}000$ warm-up steps, a sentence-level batch size of $64$, and gradient accumulation over two batches. We average the checkpoints at steps $560{,}000$, $570{,}000$, $580{,}000$, $590{,}000$, and $600{,}000$.

For R-SMILES, two stochastic forward passes produce token distributions. We compute focused KL, gold-token reinforcement, and margin ranking at non-padding positions. Path consistency compares the two length-normalized scores of the entire gold sequence, excluding padding. We set $\varepsilon=0$, $\lambda_{\mathrm{FRD}}=0.3$, $(\lambda_1,\lambda_2,\lambda_3,\lambda_4)=(1.0,0.3,0.1,0.3)$, $\kappa=8$, $\tau=2.0$, $m=0.1$, and $\gamma=0.6$. We select the loss weights by validation top-1 exact-match accuracy. Both R-SMILES variants use beam width $10$ for each of $20$ randomized SMILES representations per product~\citep{zhong2022root}. We canonicalize predictions with RDKit, remove invalid and duplicate candidates, and aggregate candidates by rank across inputs.

\subsection*{Backbone-Specific Key-Step Mapping}
Let $\mathcal{K}$ index the key steps of the recorded trajectory. For Graph2Edits, $\mathcal{K}=\{1\}$ marks the first edit. For MEGAN, we follow the randomized breadth-first edit order and mark an edit if it touches at least one edited atom for the first time. An edit touching both new and previously visited edited atoms therefore qualifies. Revisits alone and termination receive no extra weight. For R-SMILES, $\mathcal{K}=\varnothing$.

The step weight $\omega_t$ is $1+\beta$ for $t\in\mathcal{K}$ and $1$ otherwise. We divide each weighted sum in $\mathcal{L}_{\mathrm{topk}}$, $\mathcal{L}_{\mathrm{gold}}$, and $\mathcal{L}_{\mathrm{margin}}$ by the recorded trajectory length $T^\star$ (including termination), not by the sum of weights. This changes both the relative emphasis on key steps and the scale of these losses. Neither supervised cross-entropy nor path consistency uses $\omega_t$.

\subsection*{Focused Action Selection}
At step $t$, let $\mathcal{A}_t$ be the action set and $a_t^\star$ the recorded action. Each view $i\in\{1,2\}$ selects its $\min(\kappa,|\mathcal{A}_t|)$ most probable actions. Their union with $\{a_t^\star\}$ gives a shared set $\mathcal{F}_t$ satisfying
\[
\min(\kappa,|\mathcal{A}_t|)\leq|\mathcal{F}_t|\leq\min(2\kappa+1,|\mathcal{A}_t|).
\]
For example, with $\kappa=2$, selections $\{u,v\}$ and $\{u,w\}$ and gold action $d$ give $\mathcal{F}_t=\{u,v,w,d\}$. We use the same action order in both views. Restricting the full logit vector $\mathbf{z}_t^{(i)}$ to these actions gives $\mathbf{z}_{t,\mathcal{F}_t}^{(i)}\in\mathbb{R}^{|\mathcal{F}_t|}$. The focused probability vector is
\[
\widetilde{\mathbf{P}}_t^{(i)}=\operatorname{softmax}\left(\mathbf{z}_{t,\mathcal{F}_t}^{(i)}/\tau\right).
\]
Only the focused KL term uses this distribution. The full vector $\mathbf{P}_t^{(i)}=\operatorname{softmax}(\mathbf{z}_t^{(i)})$ assigns scalar probability $P_t^{(i)}(a)$ to action $a\in\mathcal{A}_t$.

\subsection*{Action Handling and Length-Normalized Decoding}
In our FoRD implementation on Graph2Edits, the first view supplies the supervised loss. For $a\in\mathcal{A}_t$, the smoothed target probability is $(1-\varepsilon)\mathbb{I}(a=a_t^\star)+\varepsilon/|\mathcal{A}_t|$, where $\mathbb{I}$ denotes the indicator function. We exclude padding steps and apply no additional chemical-validity mask to the logits. The margin loss uses the highest mean temperature-scaled logit among actions in $\mathcal{A}_t\setminus\{a_t^\star\}$.

For a target product graph $\mathcal{G}$ and a partial or completed trajectory $\mathbf{a}=(a_1,\ldots,a_T)$, we use
\[
\mathrm{score}(\mathbf{a}\mid\mathcal{G})
=\frac{\log P(\mathbf{a}\mid\mathcal{G})}{T^\alpha},
\]
where $P(\mathbf{a}\mid\mathcal{G})$ is the product of the conditional action probabilities and $T$ counts generated actions, including termination for completed trajectories. At each step, we discard extensions that fail edit execution or graph construction. We pool valid extensions with previously completed trajectories and retain up to $B$ paths with the highest scores. Search stops when all retained paths are complete or the step limit is reached. We remove atom maps and canonicalize the reactant sets of completed paths. Each unique set inherits the highest score among its retained trajectories. We rank the sets by this score.

\begin{table}[!tbp]
\centering
\footnotesize
\setlength{\tabcolsep}{3pt}
\caption{Computational cost on Graph2Edits under the reaction-class-unknown setting. Training time and peak memory are measured over five epochs after one warm-up epoch. Decoding time is measured on the USPTO-50K test split with the beam width and per-path expansion limit both set to $10$.}
\label{tab:supp_cost}
\begin{tabular}{@{}lccc@{}}
\toprule
Method & \shortstack{Train/epoch\\(min)} & \shortstack{Memory\\(GB)} & \shortstack{Decode\\(min)} \\
\midrule
Graph2Edits & 5.4 & 2.1 & 81.0 \\
FoRD & 10.2 & 4.1 & 80.1 \\
Relative & $1.9\times$ & $2.0\times$ & $1.0\times$ \\
\bottomrule
\end{tabular}
\end{table}

\subsection*{Computational Cost}
Table~\ref{tab:supp_cost} compares the two models on the same RTX 4090 GPU with the same batch size. Both use teacher forcing. FoRD uses two stochastic passes during training and one pass per state during inference. Relative to the baseline, FoRD takes $1.9\times$ as long to train per epoch and uses approximately $2\times$ the peak memory. Test decoding takes $81.0$ minutes for the baseline and $80.1$ minutes for FoRD.

\begin{table}[t]
\centering
\small
\setlength{\tabcolsep}{3pt}
\caption{Top-$k$ exact-match accuracy (\%) on USPTO-50K with reaction class unknown. Bold marks the highest value in each column. A dash denotes an unreported value.}
\label{tab:supp_augmented}
\resizebox{\columnwidth}{!}{%
\begin{tabular}{@{}lcccc@{}}
\toprule
Method & Top-1 & Top-3 & Top-5 & Top-10 \\
\midrule
Aug.\ Transformer~\citep{tetko2020state} & 53.2 & -- & 80.5 & 85.2 \\
R-SMILES (our reproduction)~\citep{zhong2022root} & 56.3 & 79.1 & 85.6 & \textbf{90.6} \\
EditRetro~\citep{han2024retrosynthesis} & \textbf{60.8} & \textbf{80.6} & \textbf{86.0} & 90.3 \\
\bottomrule
\end{tabular}%
}
\end{table}

\section*{Comparison with Augmented and Multi-Input Inference}

Table~\ref{tab:supp_augmented} compares augmented or multi-input inference protocols. The R-SMILES row uses our reproduction from the main paper; the other rows report published results.

Augmented Transformer combines SMILES augmentation with beam-search prediction~\citep{tetko2020state}. R-SMILES applies multiple SMILES representations to the same product during inference and aggregates the resulting outputs~\citep{zhong2022root}. EditRetro uses test-time sequence augmentation together with reposition sampling and a fusion-and-ranking module~\citep{han2024retrosynthesis}.

\section*{Hyperparameter Selection and Sensitivity}

\subsection*{Validation Protocol}

In the released Graph2Edits implementation, the learning-rate scheduler and checkpoint selection use validation accuracy for exact agreement with the recorded edit sequence and its atom assignments under greedy decoding. We use validation top-1 canonical reactant-set accuracy to select the decoding exponent. For R-SMILES, we average the five checkpoints listed above. We fix the selected settings before test evaluation.

\subsection*{Path-Normalization Exponent}

We vary the training-side path-normalization exponent over $\gamma\in\{0.0,0.1,0.3,0.6,1.0\}$ while fixing the inference-time length-normalization exponent at $\alpha=0.1$. All remaining training and decoding settings are fixed, and each checkpoint is selected using validation accuracy.

\begin{table}[!tbp]
\centering
\footnotesize
\setlength{\tabcolsep}{3pt}
\caption{Sensitivity to the training-side path-normalization exponent $\gamma$ on USPTO-50K under the reaction-class-unknown setting. The inference-time exponent is fixed at $\alpha=0.1$. All values are top-$k$ exact-match accuracy (\%).}
\label{tab:supp_gamma_sensitivity}
\begin{tabular}{@{}cccccc@{}}
\toprule
$\gamma$&$\alpha$&Top-1&Top-3&Top-5&Top-10\\
\midrule
0.0&0.1&57.2&\textbf{80.6}&87.1&\textbf{92.7}\\
0.1&0.1&56.4&79.9&87.1&92.4\\
0.3&0.1&56.9&80.1&86.8&92.2\\
0.6&0.1&\textbf{58.0}&79.9&86.9&92.2\\
1.0&0.1&56.9&80.0&\textbf{87.3}&92.5\\
\bottomrule
\end{tabular}
\end{table}

As shown in Table~\ref{tab:supp_gamma_sensitivity}, all evaluated settings improve top-1 accuracy over the $55.1\%$ Graph2Edits baseline. The validation-selected setting $\gamma=0.6$ achieves the highest test top-1 accuracy of $58.0\%$, while $\gamma=0.0$ and $\gamma=1.0$ achieve higher accuracy at some larger rank cutoffs. The training-side exponent $\gamma$ controls gold-path alignment, whereas the inference-side exponent $\alpha$ controls beam ranking.

\subsection*{Key-Step Weighting and Length Normalization}

\begin{table}[!tbp]
\centering
\small
\setlength{\tabcolsep}{3pt}
\caption{Interaction between key-step weighting and length-normalized decoding on Graph2Edits under the reaction-class-unknown setting. For each fixed $\beta$, $\alpha\in\{0.1,0.2,\ldots,1.0\}$ is selected by validation top-1 exact-match accuracy, and the selected pair is evaluated once on the test set.}
\label{tab:coupling}
\begin{tabular}{ccc}
\toprule
$\beta$ & Selected $\alpha$ & Test Top-1 (\%) \\
\midrule
0.0 & 0.6 & 57.2 \\
0.5 & 0.8 & 56.8 \\
1.0 & 0.6 & 57.0 \\
1.5 & 0.2 & 56.8 \\
2.0 & 0.1 & \textbf{58.0} \\
\bottomrule
\end{tabular}
\end{table}

Table~\ref{tab:coupling} evaluates the interaction between key-step weighting and length-normalized decoding by selecting $\alpha$ independently for each fixed $\beta$. With $\beta=0$, the selected $\alpha=0.6$ yields $57.2\%$ top-1 accuracy, whereas the fixed-$\alpha$ component ablation in the main paper uses $\alpha=0.1$. The validation-selected pair $(\beta,\alpha)=(2.0,0.1)$ achieves the highest reported test top-1 accuracy of $58.0\%$.

\subsection*{Focused R-Drop Hyperparameters}

\begin{table}[!tbp]
\centering
\footnotesize
\setlength{\tabcolsep}{3pt}
\caption{Hyperparameter sensitivity of Focused R-Drop on Graph2Edits under the reaction-class-unknown setting. Each block varies one hyperparameter over a predefined grid while fixing the remaining hyperparameters. Checkpoints are selected using validation accuracy and evaluated on the test split.}
\label{tab:sensitivity}
\begin{tabular}{@{}lccc@{}}
\toprule
Hyperparameter & Value & Valid Top-1 (\%) & Test Top-1 (\%) \\
\midrule
\multirow{4}{*}{$\kappa$} & 4 & 56.0 & 56.0 \\
& 8 & \textbf{57.2} & \textbf{58.0} \\
& 12 & 56.7 & 56.7 \\
& 16 & 56.2 & 56.1 \\
\midrule
\multirow{3}{*}{$\tau$} & 1.0 & 55.5 & 55.5 \\
& 2.0 & \textbf{56.5} & \textbf{58.0} \\
& 4.0 & 56.4 & 56.4 \\
\midrule
\multirow{4}{*}{$m$} & 0.05 & 56.6 & 56.8 \\
& 0.10 & \textbf{57.4} & \textbf{58.0} \\
& 0.20 & 57.0 & 56.1 \\
& 0.30 & 56.0 & 56.4 \\
\bottomrule
\end{tabular}
\end{table}

Each block uses independent initialization, stochastic training, and validation-based checkpoint selection. In Table~\ref{tab:sensitivity}, the highest validation top-1 accuracies occur at $\kappa=8$, $\tau=2.0$, and $m=0.10$ in the respective blocks. The corresponding test accuracies are all $58.0\%$ after rounding.

\section*{Reranking Analyses}

\subsection*{Fixed-Candidate Reranking}

We compare FoRD with inference-time reranking on a frozen Graph2Edits baseline. The validation and test candidate pools are independently generated using vanilla beam search with beam width $10$, per-path expansion limit $10$, maximum decoding length $9$, and search-time length-normalization exponent $\alpha=0$. Completed candidates are canonicalized and deduplicated before reranking, leaving at most ten candidates per reaction.

For each candidate reactant set $y$, let $\mathbf{a}_y$ be its retained baseline trajectory and $T_y$ its length. The logistic-regression reranker uses four candidate-level features: original beam rank, trajectory log-probability, number of predicted actions including termination, and the length-normalized trajectory score
\[
s_{0.6}(y)
=
\frac{\log P_{\mathrm{retro}}(\mathbf{a}_y\mid\mathcal{G})}{T_y^{0.6}},
\]
where $P_{\mathrm{retro}}$ is the baseline trajectory probability and $T_y$ includes termination. The binary target is $1$ if the canonicalized candidate exactly matches the recorded ground-truth reactant set and $0$ otherwise. The features are standardized using a \texttt{StandardScaler} fitted on the validation candidates. We fit logistic regression on the validation candidates with inverse regularization strength $C=1.0$, the \texttt{lbfgs} solver, balanced class weights, and a maximum of $1{,}000$ optimization iterations. These classifier settings and the feature exponent $0.6$ are fixed before test evaluation.

For length-normalized reranking alone, the exponent is selected from
$\alpha\in\{0.1,0.2,\ldots,1.0\}$ using validation top-1 exact-match accuracy, yielding $\alpha=0.1$. For the combined reranker, the final score is
\[
s_{\mathrm{LR+norm}}(y)
=
s_{0.6}(y)
+
\eta p_{\mathrm{LR}}(y),
\]
where $p_{\mathrm{LR}}(y)$ is the estimated probability of an exact match. We select the mixing weight
$\eta\in\{0.1,0.3,0.5,1.0,2.0\}$ using validation top-1 accuracy, yielding $\eta=1.0$. The selected configurations are then applied once to the test candidate pool.

\begin{table}[!tbp]
\centering
\footnotesize
\setlength{\tabcolsep}{3pt}
\caption{Top-$k$ exact-match accuracy (\%) for fixed-candidate reranking and FoRD on Graph2Edits under the reaction-class-unknown setting. All post-hoc variants reorder the same canonically deduplicated candidate pool containing at most ten candidates per reaction.}
\label{tab:supp_reranking}
\begin{tabular}{@{}lcccc@{}}
\toprule
Method & Top-1 & Top-3 & Top-5 & Top-10 \\
\midrule
Original beam ranking
& 55.1 & 77.4 & 84.0 & 90.4 \\
Length-normalized reranking
& 55.1 & 77.3 & 83.9 & 90.4 \\
Logistic reranker
& 55.1 & 77.4 & 84.0 & 90.4 \\
Logistic + normalized score
& 55.0 & 77.2 & 83.7 & 90.4 \\
\midrule
FoRD
& \textbf{58.0} & \textbf{79.9} &
\textbf{86.9} & \textbf{92.2} \\
\bottomrule
\end{tabular}
\end{table}

Table~\ref{tab:supp_reranking} shows that the fixed-pool variants achieve $55.0$--$55.1\%$ top-1 accuracy with unchanged top-10 coverage of $90.4\%$. FoRD achieves $58.0\%$ top-1 and $92.2\%$ top-10 accuracy, improving both first-ranked predictions and candidate coverage relative to the evaluated rerankers.

\subsection*{Forward-Likelihood Reranking}
We evaluate a reactant-to-product model as a post-hoc reranker. The forward model is a four-layer encoder--decoder Transformer with hidden dimension $256$, eight attention heads, feed-forward dimension $1024$, and dropout $0.1$. It is trained on the USPTO-50K training split, and the checkpoint is selected using validation token-level negative log-likelihood (NLL), yielding a validation NLL of $0.4049$.

For a retrosynthesis candidate $y$ and target product $x$, we define the forward-likelihood score as
\[
s_{\mathrm{fwd}}(y,x)
=
\frac{1}{L_x}\log P_{\mathrm{fwd}}(x\mid y),
\]
where $P_{\mathrm{fwd}}(x\mid y)$ is the probability assigned to product $x$ given reactant set $y$, and $L_x$ is the product-token length. We further consider a within-reaction standardized combination
\[
s_{\mathrm{mix}}(y,x)
=
(1-\lambda)\widetilde{s}_{\mathrm{retro}}(y)
+
\lambda\widetilde{s}_{\mathrm{fwd}}(y,x).
\]
Here, $s_{\mathrm{retro}}(y)$ is the original baseline score of the retained trajectory for $y$. Tildes denote separate z-score standardization of each score across candidates for the same product. We select the forward-score weight $\lambda\in\{0.0,0.1,\ldots,1.0\}$ by validation top-1 accuracy. The selected weight $\lambda=0$ preserves the original ranking, yielding test top-1 and top-10 accuracies of $55.1\%$ and $90.4\%$, respectively.

\section*{Robustness and Diagnostic Analyses}

\subsection*{MEGAN Key-Step Assignment Robustness}

We compare three MEGAN key-step strategies: rule-based assignment, perturbed assignment, and no key-step weighting. All variants use the same architecture, training configuration, validation-based checkpoint selection, beam width and per-path expansion limit of $10$, maximum decoding length of $16$, and $\alpha=0.1$. The rule-based variant uses $\beta=2.0$. The perturbed variant deterministically shifts each key step to the next valid non-key edit step, or to the preceding valid non-key edit step when necessary; termination is excluded. The no-weighting variant sets $\beta=0$.

\begin{table}[!tbp]
\centering
\footnotesize
\setlength{\tabcolsep}{3pt}
\caption{Sensitivity of FoRD on MEGAN to key-step assignment under the reaction-class-unknown setting. All values are top-$k$ exact-match accuracy (\%).}
\label{tab:supp_megan_key_step}
\begin{tabular}{@{}lcccc@{}}
\toprule
Key-step strategy&Top-1&Top-3&Top-5&Top-10\\
\midrule
Rule-based key step&52.1&75.5&83.4&89.9\\
Perturbed key step&51.7&76.0&83.5&90.2\\
No key-step weighting&49.2&74.3&82.4&89.7\\
\bottomrule
\end{tabular}
\end{table}

As shown in Table~\ref{tab:supp_megan_key_step}, rule-based assignment achieves the highest top-1 accuracy of $52.1\%$, exceeding perturbed assignment and no key-step weighting by $0.4$ and $2.9$ percentage points, respectively. Perturbed assignment achieves the highest top-3, top-5, and top-10 accuracies. 

\begin{figure}[t]
\centering
\includegraphics[width=\columnwidth]{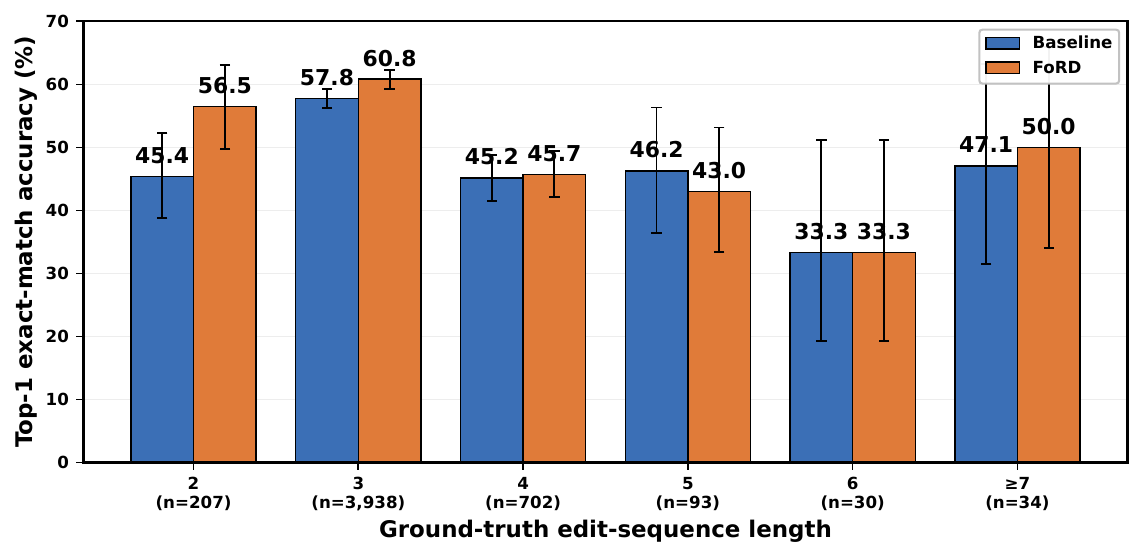}
\caption{Top-1 exact-match accuracy as a function of the ground-truth edit-sequence length on the USPTO-50K reaction-class-unknown test split. The number of reactions in each group is shown below the horizontal axis, and error bars denote $95\%$ Wilson binomial confidence intervals. The largest improvement occurs in the two-action group. The groups with lengths $6$ and $\geq 7$ contain $30$ and $34$ reactions, respectively.}
\label{fig:supp_edit_length}
\end{figure}

\subsection*{Performance by Ground-Truth Edit-Sequence Length}

We group test reactions by the length $T^\star$ of the recorded Graph2Edits trajectory, including termination (Figure~\ref{fig:supp_edit_length}).

FoRD improves top-1 accuracy from $45.4\%$ to $56.5\%$ for two-action trajectories and from $57.8\%$ to $60.8\%$ for three-action trajectories. The changes at lengths $4$, $5$, $6$, and $\geq 7$ are $+0.5$, $-3.2$, $0.0$, and $+2.9$ percentage points, respectively. The confidence intervals are wider for the longest trajectory groups.

\subsection*{Beam-Width Robustness}
We vary the beam width $B\in\{5,10,20\}$ while holding the per-path expansion limit at $10$ and the maximum decoding length at $9$. We reuse the same checkpoints at all widths, with $\alpha=0$ for the Graph2Edits baseline and $\alpha=0.1$ for FoRD.

At the reported precision, the top-1 gain is $2.9$ percentage points at all three widths. Increasing $B$ from $10$ to $20$ raises top-10 accuracy from $90.4\%$ to $90.6\%$ for the baseline and from $92.2\%$ to $92.6\%$ for FoRD.

\subsection*{Paired Statistical Significance}

We assess the top-1 improvement using an exact two-sided McNemar test on the paired predictions of the Graph2Edits baseline and FoRD over the same $5{,}004$ test reactions. The baseline is correct and FoRD is incorrect on $316$ reactions, whereas the baseline is incorrect and FoRD is correct on $461$ reactions.

\begin{table}[!tbp]
\centering
\footnotesize
\setlength{\tabcolsep}{3pt}
\caption{Paired top-1 outcomes of the Graph2Edits baseline and FoRD on USPTO-50K under the reaction-class-unknown setting.}
\label{tab:supp_mcnemar}
\begin{tabular}{@{}lcc@{}}
\toprule
& FoRD correct & FoRD incorrect \\
\midrule
Baseline correct & 2439 & 316 \\
Baseline incorrect & 461 & 1788 \\
\bottomrule
\end{tabular}
\end{table}

In Table~\ref{tab:supp_mcnemar}, FoRD makes $461-316=145$ net additional correct top-1 predictions. Accuracy rises from $2{,}755/5{,}004$ ($55.1\%$) to $2{,}900/5{,}004$ ($58.0\%$). Under the null of equal marginal accuracy, either model is equally likely to be correct on a discordant pair. The exact two-sided McNemar test on $777$ discordant pairs gives $p=2.21\times10^{-7}$.

\begin{figure}[!tbp]
\centering
\includegraphics[width=\linewidth]{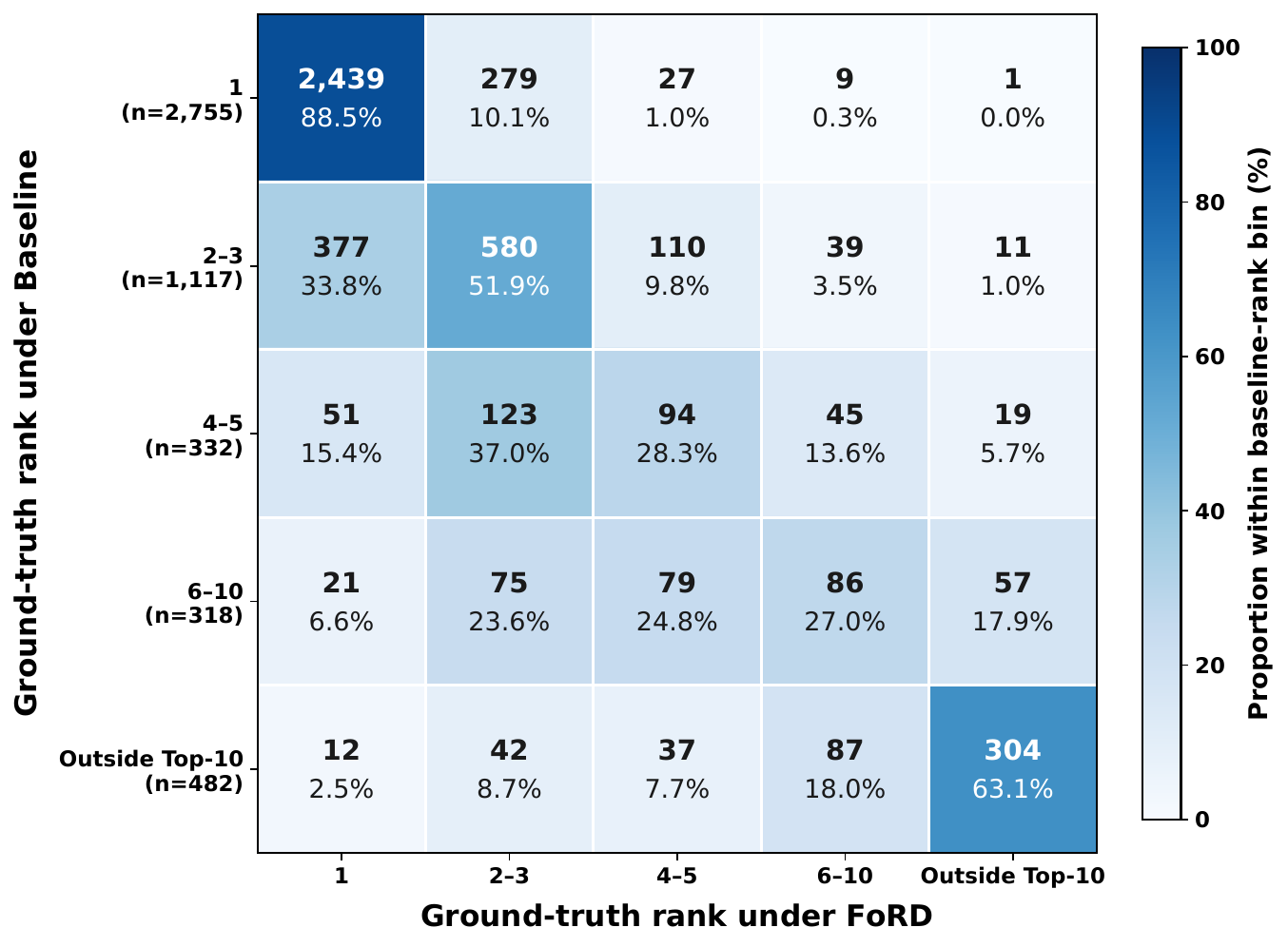}
\caption{Transition matrix of the ground-truth reactant rank from the reproduced Graph2Edits baseline to FoRD on the USPTO-50K reaction-class-unknown test split. Each cell reports the number of reactions and its row-normalized proportion within the corresponding baseline-rank bin. Cells below the main diagonal indicate moves to better rank bins, whereas cells above the diagonal indicate moves to worse rank bins.}
\label{fig:supp_rank_transition}
\end{figure}

\subsection*{Ground-Truth Rank Transitions}

Figure~\ref{fig:supp_rank_transition} compares the rank bins of the recorded reactant sets under the two models, including a separate bin for absence from the top~10.

FoRD retains $2{,}439$ of the $2{,}755$ baseline top-1 matches and loses $316$. Of the $461$ new top-1 matches, $449$ come from baseline ranks 2--10 and $12$ from outside the baseline top~10. The latter $12$ are among the $178$ reactions for which the recorded set newly enters the top~10.

\subsection*{Rank-Sensitive Evaluation at Beam 50}

We further evaluate ranking quality using a beam width and per-path expansion limit of $50$, with the maximum decoding length fixed at $9$. The Graph2Edits baseline uses the original trajectory score, whereas FoRD uses length-normalized decoding with $\alpha=0.1$. Let $r_i$ denote the rank of the ground-truth reactants for reaction $i$, with $r_i=\infty$ if the reference is absent from the candidate list. The truncated mean reciprocal rank (MRR) is computed as
\[
\mathrm{MRR}@K=\frac{1}{N_{\mathrm{rxn}}}\sum_{i=1}^{N_{\mathrm{rxn}}}\frac{\mathbb{I}(r_i\leq K)}{r_i}.
\]
Here, $N_{\mathrm{rxn}}=5{,}004$ is the number of test reactions, $K\in\{10,50\}$ is the truncation cutoff, and $\mathbb{I}(\cdot)$ is the indicator function. Reactions whose recorded ground-truth reactants occur outside the top $K$ contribute zero.

FoRD raises MRR@10 from $0.6740$ to $0.7018$, MRR@50 from $0.6773$ to $0.7045$, and top-50 accuracy from $96.1\%$ to $97.4\%$, indicating a higher average reciprocal rank within the truncated candidate lists and improved candidate coverage at beam $50$.

\subsection*{Action-Level Calibration}

We evaluate action-level calibration and prediction accuracy for the Graph2Edits baseline, R-Drop, and FoRD using deterministic teacher-forced evaluation on the reaction-class-unknown test split. Dropout is disabled, no temperature scaling or post-hoc calibration is applied, and all non-padding gold actions in the matched subset, including termination, are included.

Index the $N_{\mathrm{step}}$ evaluated steps by $j$. Let $p_j(a)$ be the predicted probability of action $a$ at step instance $j$, $g_j$ the recorded action, $\hat{a}_j=\arg\max_a p_j(a)$ the predicted action, and $c_j=p_j(\hat{a}_j)$ its confidence. We report
\[
\begin{aligned}
\mathrm{NLL}&=-\frac{1}{N_{\mathrm{step}}}\sum_j\log p_j(g_j),\\
\mathrm{Acc}&=\frac{1}{N_{\mathrm{step}}}\sum_j\mathbb{I}(\hat{a}_j=g_j),\\
\mathrm{Conf}&=\frac{1}{N_{\mathrm{step}}}\sum_j c_j.
\end{aligned}
\]
We partition the steps into $15$ equal-width confidence bins on $[0,1]$. Expected calibration error (ECE) is
\[
\mathrm{ECE}_{15}
=
\sum_{b=1}^{15}
\frac{|I_b|}{N_{\mathrm{step}}}
\left|
\operatorname{acc}(I_b)-\operatorname{conf}(I_b)
\right|.
\]
Here, $I_b$ is the set of steps assigned to confidence bin $b$, and $\operatorname{acc}(I_b)$ and $\operatorname{conf}(I_b)$ denote the empirical action accuracy and mean confidence within that bin, respectively. Empty bins contribute zero. We report $100\,\mathrm{ECE}_{15}$ as a percentage and $100(\mathrm{Conf}-\mathrm{Acc})$ as a signed gap in percentage points.

\begin{table}[t]
\centering
\footnotesize
\setlength{\tabcolsep}{3pt}
\caption{Teacher-forced calibration on the $4{,}928$ matched reactions. We pool all valid action steps before computing NLL, ECE-15, mean confidence, and accuracy.}
\label{tab:supp_calibration}
\begin{tabular}{@{}lcccc@{}}
\toprule
Method & NLL $\downarrow$ & \shortstack{ECE-15\\(\%) $\downarrow$} & \shortstack{Mean conf.\\(\%)} & \shortstack{Action acc.\\(\%)} \\
\midrule
Graph2Edits & 1.1090 & 10.45 & 92.22 & 81.77 \\
R-Drop & 0.8398 & 14.00 & 68.54 & 82.54 \\
FoRD & \textbf{0.6779} & \textbf{8.97} & 73.90 & \textbf{82.86} \\
\bottomrule
\end{tabular}
\end{table}

\begin{figure}[t]
\centering
\includegraphics[width=\columnwidth]{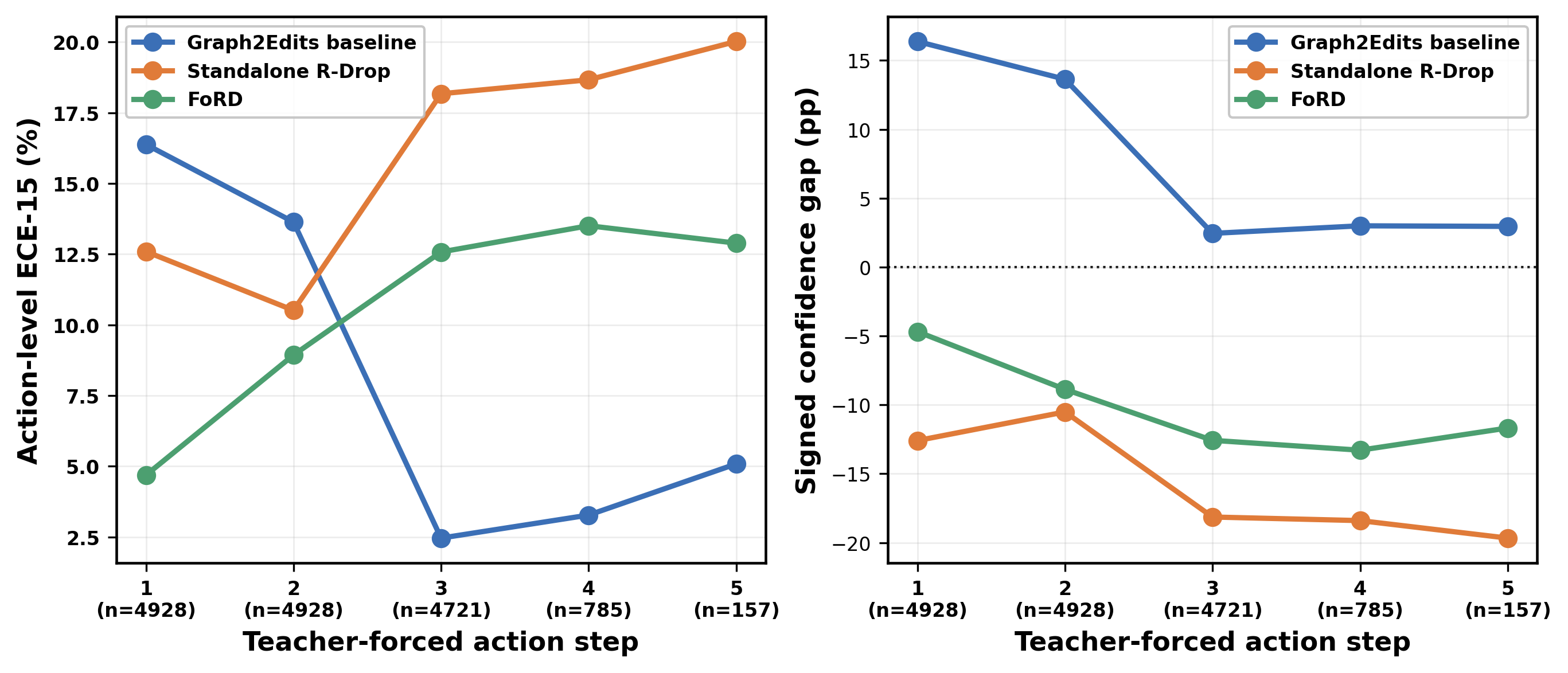}
\caption{Step-wise action-level calibration on the matched common-support subset of USPTO-50K under the reaction-class-unknown setting. The left panel reports ECE-15 using 15 equal-width confidence bins. The right panel reports the signed confidence gap, defined as mean confidence minus action accuracy; positive and negative values indicate overconfidence and underconfidence, respectively. Only steps containing at least $100$ gold actions are shown.}
\label{fig:supp_calibration_steps}
\end{figure}

The three Graph2Edits-based checkpoints share identical chemical actions and action indices, with $152$ atom-level action types (including leaving-group attachments), $6$ bond action types, and a separate termination action. Their serialized vocabularies differ in nine SMILES spellings that are chemically equivalent according to RDKit. We evaluate action-level calibration on a matched common-support subset of $4{,}928$ test reactions ($98.5\%$) whose complete recorded ground-truth action sequences are representable under all three serialized vocabularies. This subset is fixed before evaluation, and all models are compared on identical reactions and teacher-forced action steps. The remaining $76$ reactions comprise $71$ cases affected by SMILES spelling mismatches and five out-of-vocabulary cases. Canonical action matching expands the representable subset to $4{,}999$ reactions. The calibration results in Table~\ref{tab:supp_calibration} and Figure~\ref{fig:supp_calibration_steps} use the original $4{,}928$-reaction subset, while the main Graph2Edits top-$k$ results are computed on the complete $5{,}004$-reaction test split, including prediction failures.

FoRD has the lowest NLL ($0.6779$) and ECE-15 ($8.97\%$) and the highest action accuracy ($82.86\%$). From the displayed means, the signed gaps are $+10.45$ points for the baseline, $-14.00$ for R-Drop, and $-8.96$ for FoRD. Unlike the signed gap, ECE takes the absolute difference within each bin before averaging.

Figure~\ref{fig:supp_calibration_steps} further decomposes the calibration metrics by teacher-forced action step.

FoRD achieves the lowest ECE-15 at the first two action steps, while Graph2Edits achieves lower ECE-15 at steps $3$--$5$. The micro-averaged calibration results in Table~\ref{tab:supp_calibration} favor FoRD.

\begin{figure*}[!tbp]
\centering
\includegraphics[width=\linewidth]{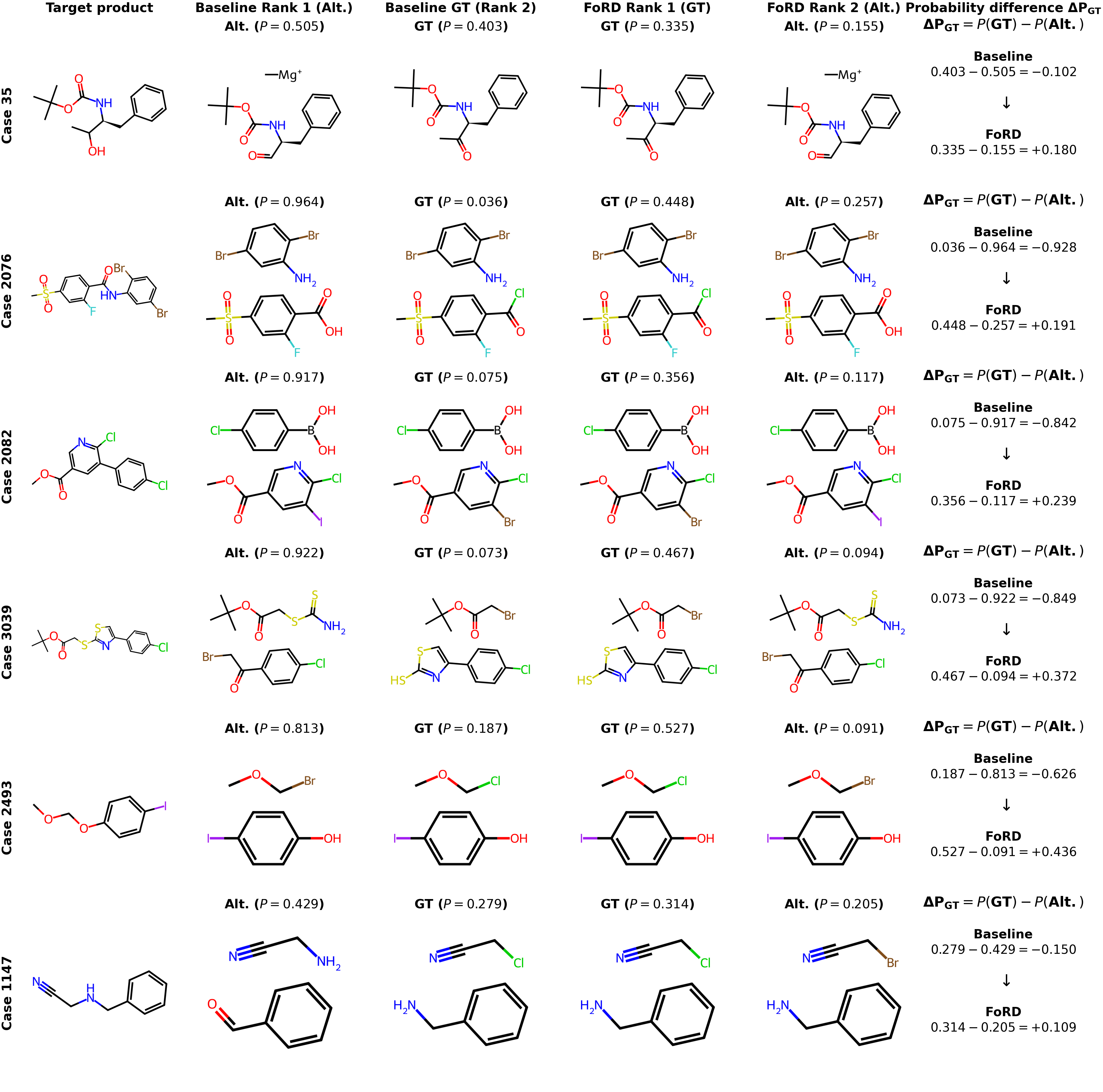}
\caption{\textbf{Extended case studies of corrections to the generation--ranking gap.} Each row shows the target product, the baseline rank-1 non-GT alternative, the recorded ground-truth reactants ranked second by the baseline, the ground-truth reactants promoted to rank~1 by FoRD, and the highest-scoring non-GT alternative under FoRD. GT and Alt.\ denote the recorded ground-truth reactants and the highest-scoring non-GT candidate, respectively. The rightmost column reports $\Delta P_{\mathrm{GT}}=P(\mathrm{GT})-P(\mathrm{Alt.})$. Displayed values are raw trajectory probabilities, while candidate ranks follow the decoding scores. Cases~35 and~2076 correspond to the examples in the main paper. Probability differences are computed before rounding.}
\label{fig:supp_case_comparison}
\end{figure*}

\section*{Case Studies and Trajectory-Level Analyses}

\subsection*{Length-Normalized Decoding Illustration}

\begin{figure}[!tbp]
\centering
\includegraphics[width=\linewidth]{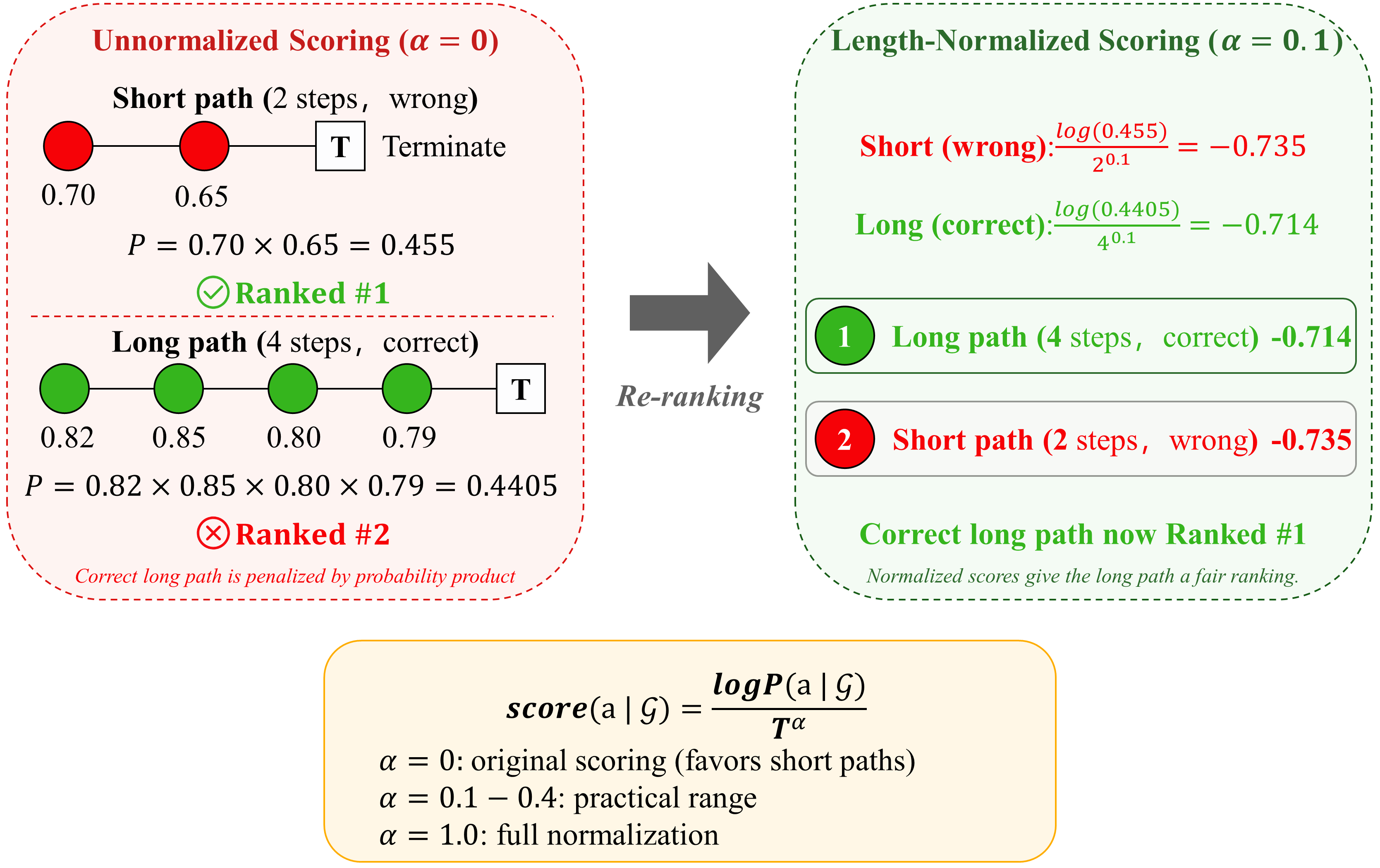}
\caption{Length-normalized decoding with $\alpha=0.1$. The shorter incorrect trajectory has raw probability $0.455$ and the longer correct trajectory has probability $0.4405$. Their normalized scores are $\log(0.455)/2^{0.1}\approx-0.735$ and $\log(0.4405)/4^{0.1}\approx-0.714$, respectively. The longer trajectory ranks first.}
\label{fig:supp_length_penalty}
\end{figure}

Figure~\ref{fig:supp_length_penalty} illustrates a ranking reversal under length normalization.

\subsection*{Extended Ranking-Correction Case Studies}
Figure~\ref{fig:supp_case_comparison} adds four reactions to the two examples in the main paper. In all six cases, the recorded reactant set moves from baseline rank~2 to FoRD rank~1.

For Cases~35, 2076, 2082, 3039, 2493, and~1147, respectively, $\Delta P_{\mathrm{GT}}$ changes from $-0.102$ to $+0.180$, $-0.928$ to $+0.191$, $-0.842$ to $+0.239$, $-0.849$ to $+0.372$, $-0.626$ to $+0.436$, and $-0.150$ to $+0.109$.

In the first five cases listed above, the baseline winner becomes the FoRD runner-up. In Case~1147, the runner-up under FoRD differs from the baseline winner, so the two probability gaps compare the recorded set with different alternatives.

\begin{table}[t]
\centering
\footnotesize
\setlength{\tabcolsep}{3pt}
\caption{Ranking corrections for long recorded trajectories. GT length is $T^\star$, including termination. For each model, let $\mathbf{a}_{\mathrm{GT}}$ and $\mathbf{a}_{\mathrm{Alt}}$ be its retained paths for the recorded set and highest-ranked alternative. The score margin is $\Delta_{\mathrm{GT}}=\mathrm{score}(\mathbf{a}_{\mathrm{GT}}\mid\mathcal{G})-\mathrm{score}(\mathbf{a}_{\mathrm{Alt}}\mid\mathcal{G})$. Each path uses its own length, with $\alpha=0$ for the baseline and $\alpha=0.1$ for FoRD. Margins are computed before rounding.}
\label{tab:supp_long_cases}
\begin{tabular}{@{}ccccc@{}}
\toprule
Case & \shortstack{GT\\length} & \shortstack{Baseline\\GT rank} & \shortstack{FoRD\\GT rank} & \shortstack{$\Delta_{\mathrm{GT}}$\\(Baseline $\to$ FoRD)} \\
\midrule
3918 & 8 & 3 & 1 & $-2.604\rightarrow+1.603$ \\
3960 & 7 & 5 & 1 & $-1.583\rightarrow+0.089$ \\
4265 & 6 & 2 & 1 & $-0.632\rightarrow+0.431$ \\
\bottomrule
\end{tabular}
\end{table}

\subsection*{Long-Trajectory Ranking Corrections}

To complement the aggregate edit-length analysis in Figure~\ref{fig:supp_edit_length}, Table~\ref{tab:supp_long_cases} summarizes three corrected reactions whose recorded ground-truth trajectories contain six to eight Graph2Edits actions, including termination.

In Case~3960, FoRD assigns the recorded set a lower raw trajectory probability than the runner-up ($0.1220$ versus $0.1311$) but a higher normalized score ($-1.732$ versus $-1.820$). This reverses the ordering of the two paths.

\begin{table}[t]
\centering
\footnotesize
\setlength{\tabcolsep}{3pt}
\caption{Extended cumulative ablation on Graph2Edits under the reaction-class-unknown setting. The first two rows use $\alpha=0$; the last two use validation-selected decoding exponents. All values are top-$k$ exact-match accuracy (\%).}
\label{tab:supp_extended_cumulative}
\begin{tabular}{@{}p{0.48\columnwidth}cccc@{}}
\toprule
Configuration & Top-1 & Top-3 & Top-5 & Top-10 \\
\midrule
Graph2Edits baseline & 55.1 & 77.4 & 84.0 & 90.4 \\
\quad + Label-smoothed supervision & 56.0 & 79.6 & 86.3 & 91.9 \\
\quad + Length-normalized decoding & 56.8 & 79.7 & 86.4 & 92.1 \\
\quad + Focused R-Drop objective (all terms) & \textbf{58.0} & \textbf{79.9} & \textbf{86.9} & \textbf{92.2} \\
\bottomrule
\end{tabular}
\end{table}

\section*{Extended Ablation Analyses}

\subsection*{Cumulative Ablation Across Rank Cutoffs}
Table~\ref{tab:supp_extended_cumulative} reports top-$k$ accuracy for the successive training and decoding configurations.

Top-1 accuracy rises from $55.1\%$ to $58.0\%$ across the four rows. The final configuration uses the complete Focused R-Drop objective with key-step weighting and gains $1.2$ percentage points over the preceding configuration.

\begin{table}[t]
\centering
\footnotesize
\setlength{\tabcolsep}{3pt}
\caption{Extended component ablation of Focused R-Drop on Graph2Edits under the reaction-class-unknown setting. All values are top-$k$ exact-match accuracy (\%). R-Drop uses $\varepsilon=\alpha=0$; FoRD and its ablations use $\alpha=0.1$.}
\label{tab:supp_extended_component}
\begin{tabular}{@{}p{0.48\columnwidth}cccc@{}}
\toprule
Variant & Top-1 & Top-3 & Top-5 & Top-10 \\
\midrule
R-Drop & 56.4 & 79.7 & 86.3 & 91.9 \\
\midrule
Focused R-Drop objective (all terms) & \textbf{58.0} & \textbf{79.9} & 86.9 & 92.2 \\
\quad w/o gold reinforcement & 57.0 & \textbf{79.9} & 86.9 & 92.3 \\
\quad w/o margin loss & 56.5 & 79.8 & \textbf{87.0} & \textbf{92.5} \\
\quad w/o path consistency & 57.1 & 79.7 & 86.7 & 92.2 \\
\quad w/o key-step weighting ($\beta=0$) & 56.5 & \textbf{79.9} & 86.5 & 92.1 \\
\quad top-$\kappa$ KL $\rightarrow$ full-vocab KL & 56.8 & 79.4 & 86.8 & 92.2 \\
\bottomrule
\end{tabular}
\end{table}

\subsection*{Component Ablation Across Rank Cutoffs}

Table~\ref{tab:supp_extended_component} compares FoRD with the R-Drop control and individual ablations. The full-vocabulary KL variant replaces $\mathcal{F}_t$ with $\mathcal{A}_t$ in the KL term while retaining temperature scaling, gold-action reinforcement, margin ranking, path consistency, and key-step weighting.

The complete Focused R-Drop objective achieves the highest top-1 accuracy of $58.0\%$. Removing the margin loss increases top-5 and top-10 accuracy to $87.0\%$ and $92.5\%$, respectively, while reducing top-1 accuracy to $56.5\%$. Removing gold reinforcement also increases top-10 coverage while reducing top-1 accuracy. In these ablations, the best top-1 and top-10 results occur under different configurations.

\subsection*{Key-Step Weighting Under Fixed Decoding Exponents}
We evaluate FoRD with and without key-step weighting using fixed decoding exponents $\alpha=0$ and $\alpha=0.1$.

\begin{table}[!tbp]
\centering
\footnotesize
\setlength{\tabcolsep}{3pt}
\caption{Effect of key-step weighting under fixed decoding exponents on Graph2Edits in the reaction-class-unknown setting. Values are top-1 exact-match accuracy (\%).}
\label{tab:supp_key_step_control}
\begin{tabular}{@{}lcc@{}}
\toprule
Key-step weighting & $\alpha=0$ & $\alpha=0.1$ \\
\midrule
Disabled ($\beta=0$) & 56.3 & 56.5 \\
Enabled ($\beta=2.0$) & \textbf{58.0} & \textbf{58.0} \\
\bottomrule
\end{tabular}
\end{table}

Table~\ref{tab:supp_key_step_control} shows that key-step weighting improves top-1 accuracy by $1.7$ percentage points at $\alpha=0$ and $1.5$ points at $\alpha=0.1$. The improvement is observed both with and without length-normalized decoding.

\section*{Additional Evaluation Metrics}

\subsection*{Round-Trip Consistency}
For each test product, we pass the top-ranked predicted reactant set from each retrosynthesis model to the same forward predictor. Strict round-trip top-1 accuracy is the fraction of the $5{,}004$ test reactions for which the top-ranked forward prediction exactly matches the target product. Failed predictions count as misses. This metric compares products, whereas retrosynthesis exact match compares reactant sets.

\begin{table}[!tbp]
\centering
\footnotesize
\setlength{\tabcolsep}{3pt}
\caption{Strict round-trip top-1 accuracy of Graph2Edits and FoRD on USPTO-50K using the same forward predictor.}
\label{tab:supp_round_trip}
\begin{tabular}{@{}lc@{}}
\toprule
Method & Round-trip Top-1 (\%) \\
\midrule
Graph2Edits baseline & 79.46 \\
FoRD & \textbf{81.41} \\
\bottomrule
\end{tabular}
\end{table}

As shown in Table~\ref{tab:supp_round_trip}, FoRD improves strict round-trip top-1 accuracy from $79.46\%$ to $81.41\%$, a gain of $1.95$ percentage points.

\subsection*{Candidate Structural Diversity}
For two candidates with Morgan fingerprints $f$ and $g$, we define their distance as $1-\operatorname{Tanimoto}(f,g)$, where $\operatorname{Tanimoto}$ denotes fingerprint similarity. We report mean pairwise distance among candidates for the same product. All variants use beam width $10$ and $\alpha=0.1$.

\begin{table}[!tbp]
\centering
\footnotesize
\setlength{\tabcolsep}{3pt}
\caption{Candidate structural diversity and top-1 exact-match accuracy of FoRD variants. Higher mean Tanimoto distance indicates greater structural diversity.}
\label{tab:supp_diversity}
\begin{tabular}{@{}lcc@{}}
\toprule
Variant & Mean distance $\uparrow$ & Top-1 (\%) $\uparrow$ \\
\midrule
FoRD & 0.4469 & \textbf{58.0} \\
\quad w/o gold reinforcement & \textbf{0.4626} & 57.0 \\
\quad w/o margin loss & 0.4481 & 56.5 \\
\bottomrule
\end{tabular}
\end{table}

In Table~\ref{tab:supp_diversity}, removing gold reinforcement gives the largest mean distance ($0.4626$), while full FoRD gives the highest top-1 accuracy ($58.0\%$).
\clearpage
\endgroup
\end{document}